\documentclass{midl} % Include author names
\usepackage{booktabs}
\usepackage{bm}
\usepackage{mwe} % example images for placeholders
\usepackage[normalem]{ulem}
\usepackage{enumitem}% http://ctan.org/pkg/enumitem
\usepackage{longtable}
\usepackage{mathtools}

\newcommand{\Kanchor}{1024}                  % primitives of the anchor model (K ablation: 256, 2048, 4096)
\jmlrvolume{-- Under Review}
\jmlryear{2027}
\jmlrworkshop{Full Paper -- MIDL 2027 submission}
\editors{Under Review for MIDL 2027}

\title[Fast and Controllable Generative Gaussian Representations]{From Fitting to Sampling: Fast and Controllable Generative Gaussian Representations for Sparse Cardiac MRI}

\midlauthor{%
  \Name{Niklas Bubeck\midljointauthortext{Contributed equally.}\nametag{$^{1,2,3}$}} \Email{niklas.bubeck@tum.de}\\
  \Name{Nil Stolt-Ans\'o\midlotherjointauthor\nametag{$^{1,2,3}$}} \Email{nil.stolt@tum.de}\\
  \Name{Daniel Rueckert\nametag{$^{1,2,3,4}$}} \Email{daniel.rueckert@tum.de}\\
  \addr $^{1}$ Chair for AI in Healthcare and Medicine, Technical University of Munich, Munich, Germany\\
  \addr $^{2}$ Technical University of Munich University Hospital, Munich, Germany\\
  \addr $^{3}$ Munich Center for Machine Learning (MCML), Munich, Germany\\
  \addr $^{4}$ Department of Computing, Imperial College London, United Kingdom
}

\begin{document}

\maketitle

\begin{abstract}
Routine cardiac magnetic resonance (CMR) imaging acquires thick two-dimensional slices separated by large gaps.
This leaves the anatomy between imaging planes unobserved, making volumetric reconstruction ill-posed.
Continuous representations offer acquisition-aware reconstruction, but conventional implicit and explicit methods require subject-specific optimization and rely on their inductive biases to interpolate missing anatomy. We propose to amortize this inverse problem across a population by learning a conditional flow-matching model that generates continuous anisotropic 3D Gaussian representations directly from sparse CMR slices. With alternating short-axis slices withheld, our method generates a compact continuous representation in $0.27$\,s, approximately $63\times$ faster than per-subject Gaussian fitting and $144\times$ faster than SIREN, while improving withheld-slice PSNR by $1.28$\,dB over the strongest baseline. The advantage increases with input sparsity. By varying the training-time balance between parameter-space flow matching and image-space photometric supervision, we investigate the resulting trade-off between distortion, perceptual quality, and predictive variability. Our findings distinguish the role of photometric supervision in improving conditioning from its role in contracting sample variability, motivating a perception-distortion interpretation.
% Recovering a continuous three-dimensional representation from such data is ill-posed: How much should nearby slices be weighted? How much should a population prior be utilized?
% Per-subject implicit and explicit representations are learned interpolators that exclusively rely on available image information.
% On the other hand, existing cohort-wide representations learn data-driven priors, but are limited in how effectively they utilize it. 
% We propose a conditional flow-matching model that generates a set of anisotropic 3D Gaussian primitives directly from sparse CMR slices.
% During training, our approach allows controllable weighting between data-driven prior gradients and subject-specific reconstruction gradients.
% Framed by the perception-distortion trade-off, this weighting traces an empirical Pareto frontier between distortion and perceptual quality that no baseline improves upon.
% Under a high sparsity setting, our results show we are able to generate higher quality reconstructions than existing implicit and explicit baselines on held-out views.
% Furthermore, our method is able to fit new representations on unseen subjects substantially faster than any existing method, about 70× faster than per-subject Gaussian fitting (0.23 s against 16 s) and 3× faster than the slice-densification baselines. 
\end{abstract}


\begingroup\renewcommand{\thefootnote}{}\renewcommand{\footnoterule}{}\footnotetext{Project page and code repository: \href{https://niklasbubeck.com/CMR-Gaussian-Prior/}{CMR-Gaussian-Prior.github.io}}\endgroup
% \begingroup\renewcommand{\thefootnote}{}\renewcommand{\footnoterule}{}\footnotetext{Project page and code repository: \href{https://niklasbubeck.github.io/CMR_GenGR.github.io/}{CMR\_GenGR.github.io}}\endgroup
% \footnotetext{Project page: \href{https://niklasbubeck.github.io/project_name.github.io/}{Project\_name.github.io}}

%% =========================Introduction==========================================

\section{Introduction}
\label{sec:intro}
Cardiac magnetic resonance (CMR) provides detailed anatomical and functional information that is central to the diagnosis, treatment planning, and monitoring of cardiovascular disease~\cite{leiner2020scmr}. However, routine cardiac MRI is acquired under stringent temporal and respiratory constraints. Cardiac motion necessitates temporally precise ECG-gated sampling, requiring data across multiple heartbeats to produce a single slice.
Because of the time constraints in clinical settings and the limited information gain that comes from acquiring denser slice stacks, routine protocols acquire two-dimensional slices with substantial inter-slice gaps and slice thicknesses.
In a typical protocol, a stack of short-axis (SAX) slices will be acquired to provide rough volumetric and radial motion measurements, while three additional orthogonal long-axis (LAX) slices help assess longitudinal motion.
Although these acquisitions provide high-resolution in-plane views within practical examination times, anatomical structures between imaging planes remain unobserved, making volumetric reconstruction ill-posed.

% These acquisitions excel in providing high-resolution in-plane views of cardiac function within a practical examination time. 
% But their limitations result in an incomplete representation of the three-dimensional anatomy, as structures located between imaging planes remain unobserved. 

% Without additional anatomical knowledge, the accuracy of interpolation from sparse views is largely determined by the inductive bias of the chosen representation.
% One strategy could be to favor smooth solutions. 
% This effectively models the mean of plausible reconstructions, but fails to provide visually detailed structure.
% On the other hand, attempting to synthesize highly detailed predictions risks hallucinating detail not present in the ground-truth anatomy.
% % Similarly, deterministic estimators trained with an $\ell_2$ loss tend towards the mean of plausible anatomies, potentially suppressing structural variation~\cite{rahaman2019spectral,ledig2017srgan}.
% This is commonly known as the \textit{Perception-Distortion trade-off}~\cite{blau2018perception}.
% Rather than picking a fixed optimum along this trade-off, population-level generative priors allow navigating along the Pareto-optimal frontier by picking a balance between low distortion (eg. mean squared error) and high perception (eg. Inception distance).
% Allowing a user to yield anything from accurate but over-smoothed estimates, to perceptually realistic but less faithful samples.

\begin{figure}[t]
\centering
\includegraphics[width=\linewidth]{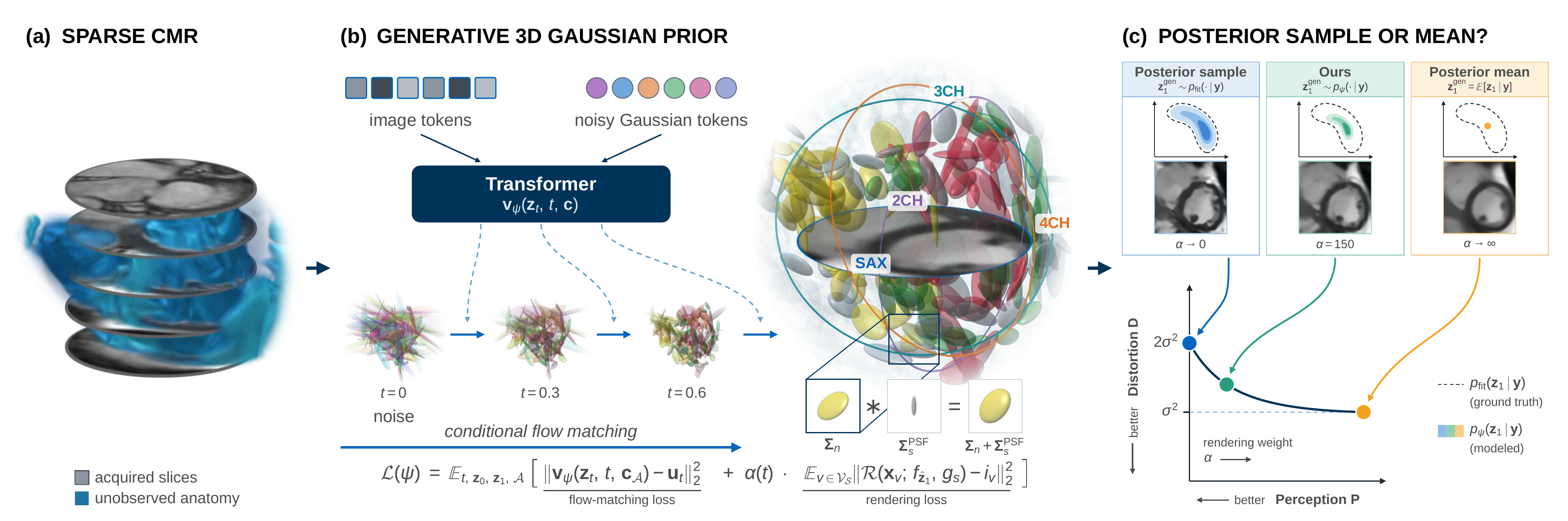}
\caption{\textbf{Methodological outline.} (a) Cardiac data is made of sparse slices. Anatomical details in unobserved regions must be assumed from prior knowledge. (b) A generative prior is learned over explicit Gaussians. (c) Given the rendering loss, the framework is formalized under the perception-distortion trade-off.}
\label{fig:mainfig}
\end{figure}

\paragraph{Slice densification methods.}
One research avenue involves using learned densification methods that leverage the grid-based nature of a SAX stack to predict intermediate voxel grids~\cite{dmcvr,calid}.
While these approaches effectively amortize reconstruction, they fail to account for three important characteristics of CMR acquisitions: 1) \textit{Inter-slice motion}, where motion correction of independently acquired slices may result in non-parallel acquisition planes, invalidating conventional through-plane interpolation. 2) \textit{Orientation-dependent acquisition physics}, which cannot be faithfully reproduced when synthesizing LAX views through interpolation of SAX slices. 3) \textit{Resolution variability}, which is poorly accommodated by fixed voxel-grid representations. Furthermore, the cubic memory scaling of volumetric grids with spatial resolution limits their applicability to increasingly high-resolution acquisitions.
% Whereas these approaches amortize reconstruction effectively, they rely on assumptions that fail to capture the nuances of CMR data: inter-slice motion, orientation-dependent physical properties, and resolution variation across a cohort.
% In the case of motion, due to each slice being an independent acquisition, creating accurate volumetric reconstructions necessitates performing motion correction on the slice rigid parameters.
% This results in short-axis slices not remaining parallel, breaking any assumption that slice generation can happen along the z-axis stack.
% Regarding orientation, slice densification methods can only generate slices with the orientation-dependent scanner phenomena of the slices it is interpolating.
% Therefore, attempting to synthesize LAX views via interpolation from SAX slices is conceptually flawed.
% Furthermore, because these methods operate in the voxel-grid domain, they are unable to handle arbitrary resolutions. 
% Finally, for grid-reliant architectures, memory requirements scale exponentially with image resolution, which limits their ability to effectively scale alongside ever-improving imaging capabilities.

% We thus make the argument that an appropriate architecture for Slice-to-Volume (SVR) reconstruction in CMR data should be able to: handle slices in any orientation, organically incorporate scanner-related physical properties, be independent of image resolution, and most importantly have the ability to utilize a learnable prior of the heart in order to extrapolate beyond the acquired data.  

\paragraph{Implicit neural representations (INR).}
Continuous coordinate-based representations overcome these geometric limitations by describing anatomy independently of the acquisition grid, allowing arbitrary-resolution rendering and explicit modeling
of acquisition physics~\cite{xu2023nesvor}. However, conventional per-subject fitting introduces two fundamental limitations: the computational cost of optimizing a new representation for every subject and the inability to leverage learned population-level anatomical knowledge.
This leaves the reconstruction of unobserved regions largely governed by the inductive bias of the representation itself.

% Coordinate-based networks are learned interpolators fitted to acquired image samples, representing a volume as a continuous function.
% Unlike slice densification methods, INRs are not grid-reliant, agnostic to resolution, and are able to model physical properties of the scanning process~\cite{xu2023nesvor}.
% One such physical property relevant to CMR images are orientation-dependent partial volume effects.
% Recent work overcomes this by modeling the Point Spread Function (PSF) of the acquisition process~\cite{xu2023nesvor}.
% However, this is an expensive process involving the approximation of an integral using Monte-Carlo sampling, requiring high number of network evaluations. 

To address the latter limitation, several approaches have sought to incorporate population-level priors into implicit representations. One such approach is meta-learning, whereby a shared weight initialization is optimized to model the population mean~\cite{nichol2018reptile}.
% At inference, the full set of weights are optimized while fitting a new subject. 
During subject fitting, the learned initialization provides an initial population bias, but the influence of the prior deteriorates the more fitting steps are taken.
A more widely used approach involves auto-decoder schemes~\cite{park2019deepsdf}, whereby cohort-wide representations share a decoder across a dataset, with a latent code used to condition the network to a specific subject.
At inference, a frozen decoder takes the role of a prior, constraining the optimization of new latents within plausible volumes.
% However, global codes are known to lack the capacity to model high-frequency detail and training time scales poorly with dataset size.
% Recent approaches formulate the latent code as interpolatable feature grids~\cite{lombardi2019neural} that represent local content more faithfully.
Most recently, diffusion processes have been applied to implicit representations~\cite{erkocc2023hyperdiffusion}.
Unlike previous methods, these approaches model a prior as a distribution.

\paragraph{Explicit Gaussian representations.}
% Following the pioneering work of 3D Gaussian splatting~\cite{3dgs}, a plethora of medical imaging applications have demonstrated the flexibility of explicit representation across a wide of modalities such as ultrasound~\cite{Eid2026}, computed tomography~\cite{Zha2024} and X-ray imaging~\cite{Cai2024}, and endoscopy~\cite{Huang2024}.
Complementing these developments, explicit Gaussian representations address the computational limitations of implicit representations. Following recent trends ~\cite{3dgs}, Gaussian primitives have been applied towards image representation tasks, drastically decreasing fitting times~\cite{zhang2025imageGS}.
For MRI applications, Gaussian representations possess analytical properties that further compound their efficiency gains over their implicit counterparts~\cite{stolt2026implicit}.
Most notably, \citet{dannecker2026svr} exploit the closed-form convolution of Gaussians to analytically model the acquisition PSF without the compute and precision limitations of INRs.

Population-level priors for explicit representations are notably under-explored.
Works such as \citet{vonluetzow2026gaussiangpt} rely on latent grids to autoregressively generate Gaussian volumes.
On the other hand, \citet{shabanov2026freerange} more generally utilize flow-matching directly on unordered 3D Gaussian sets, allowing grid-free generative priors to fill-in unobserved regions.

\paragraph{Generative amortization of continuous representations.}
Building on these developments, we directly generate acquisition-aware Gaussian representations conditioned on sparse CMR slices, shifting computation from subject-specific optimization to population-level training. Beyond computational efficiency, our framework enables training-time control over the perception-distortion trade-off.
Our contributions are threefold:

\begin{itemize}[nosep, parsep=0pt, partopsep=0pt, topsep=0pt, itemsep=2pt]

    \item \textit{Efficient continuous representations.}
    We introduce Gaussian representations for cardiac MR volume reconstruction, leveraging their efficient rendering properties to improve subject-specific fitting, while handling arbitrary slice geometries and resolutions.

    \item \textit{Generative amortization.}
    We introduce a conditional flow-matching prior over Gaussian primitives, achieving $63\times$ and $144\times$ faster reconstruction than per-subject Gaussian fitting and SIREN, respectively, while improving withheld-slice PSNR by $1.28$\,dB over the strongest population-level baseline.

    \item \textit{Controllable generative reconstruction.}
    We formalize learned interpolation through the lens of the perception-distortion trade-off and investigate how photometric supervision controls the balance between subject-specific fidelity and distributional realism.

\end{itemize}

\section{Preliminaries}
\label{sec:preliminaries}

% Requires: amsmath, amssymb, bm (optional). Citation keys are placeholders:
%   sitzmann2020siren, kerbl20233dgs, xu2023nesvor, dannecker2025gsvr, Kuklisova2012, Rousseau2005

\subsection{Coordinate-based representations}
\label{sec:prelim_continuous}

Let $\Omega \subset \mathbb{R}^3$ denote a world coordinate system and $\mathcal{I}: \Omega \rightarrow \mathbb{R}$ the underlying intensity field of the imaged anatomy.
The scanner does not observe $\mathcal{I}$ directly, but only a discrete set of voxels $\mathcal{V}$ that make up an image $I = \{(\mathbf{x}_v, i_v)\}_{v=1}^{|\mathcal{V}|}$, where $\mathbf{x}_v \in \Omega$ is the world-space center of voxel $v$ and $i_v$ its measured intensity.
A continuous representation approximates the field $\mathcal{I}$ with a parametric function $f_{\theta}: \Omega \rightarrow \mathbb{R}$ that can be queried at any coordinate $\mathbf{x} \in \Omega$, independent of the resolution, orientation, or spacing of the acquired data.
Starting from an initialization $\theta^{(0)} \sim p_{\mathrm{init}}$, its parameters $\theta$ are optimized via gradient steps on a reconstruction loss:
\begin{equation}
\theta^{(t+1)} = \theta^{(t)} - \gamma\,\nabla_{\theta} \sum_{v=1}^{|\mathcal{V}|} \mathcal{L}_{\mathrm{rec}}\big(\hat{i}_v(\theta^{(t)}),\, i_v\big),
\label{eq:fitting}
\end{equation}
where $\hat{i}_v(\theta)$ is the intensity predicted for voxel $v$ and $\gamma$ the step size.
After $T$ steps, fitting has transported a sample of $p_{\mathrm{init}}$ to a fitted representation $\theta^{(T)}$. 
\paragraph{Explicit representations.}
Traditionally, implicit representations parameterize $f_{\theta}$ as a multi-layer perceptron (MLP), so that $\theta = \{\mathbf{W}_l, \mathbf{b}_l\}_{l=1}^{L}$ is the set of network weights and biases for all $L$ layers.
An explicit representation replaces the network with a set of $N$ anisotropic 3D Gaussians $\theta=\{\theta_n\}_{n=1}^{N}$~\cite{3dgs}.
Each Gaussian primitive $n$ is parametrized as $\theta_n=(\boldsymbol{\mu}_n,\mathbf{\Sigma}_n,c_n)$, with mean $\boldsymbol{\mu}_n \in \mathbb{R}^3$, covariance $\mathbf{\Sigma}_n \in \mathbb{R}^{3\times3}$, and intensity $c_n \in \mathbb{R}$. 
In this work we consider the partition-of-unity (PoU) weighting scheme~\cite{zhang2025imageGS}, where the field is evaluated at a query point $\mathbf{x}$ as a blend of the primitives: 

\begin{equation}
f_{\theta}(\mathbf{x}) = \sum_{n=1}^{N} c_n\,w_n(\mathbf{x}), \qquad
w_n(\mathbf{x}) = \frac{G(\mathbf{x}; \boldsymbol{\mu}_n,\mathbf{\Sigma}_n)}
                       {\sum_{j=1}^{N} G(\mathbf{x}; \boldsymbol{\mu}_j,\mathbf{\Sigma}_j) + \delta}\,
\label{eq:pou}
\end{equation}
%% [NOTATION] previous version (commented out):
% where $G(\mathbf{x}; \boldsymbol{\mu},\mathbf{\Sigma}) = \exp\!\big(-\tfrac{1}{2}(\mathbf{x}-\boldsymbol{\mu})^\top \mathbf{\Sigma}^{-1} (\mathbf{x}-\boldsymbol{\mu})\big)$, and $\epsilon$ is a small constant for stability. 
%% [NOTATION] corrected version:
where $G(\mathbf{x}; \boldsymbol{\mu},\mathbf{\Sigma}) = \exp\!\big(-\tfrac{1}{2}(\mathbf{x}-\boldsymbol{\mu})^\top \mathbf{\Sigma}^{-1} (\mathbf{x}-\boldsymbol{\mu})\big)$, and $\delta$ is a small constant for stability. 
We provide a comprehensive comparison to an additive weighting scheme in Appendix~\ref{app:gaussian}.
% PoU has been shown to more efficiently capture uniform intensity regions~\cite{zhang2025imageGS}
% In contrast to the INR, every parameter is directly interpretable: $\boldsymbol{\mu}_j$ is \emph{where} a primitive lives, $\mathbf{\Sigma}_j$ is the extent and orientation of the region it describes, and $c_j$ is the intensity it contributes.
% Since $g_j$ decays rapidly, each primitive has effectively compact support; the field at $\mathbf{x}$ depends only on a small neighbourhood $\mathcal{S}(\mathbf{x}) \subset \{1,\dots,N\}$ of nearby primitives, and gradients are correspondingly local.

% \subsection{Point spread function modeling}
% \label{sec:prelim_psf}
\paragraph{Slice rendering.}
Due to finite scanner resolution, each voxel is an integration of signal from a neighborhood of tissue, giving rise to partial volume effects.
This spatial integration is described by the point-spread function (PSF)~\cite{Rousseau2005}.
To render the voxel intensity $\hat{i}_v$ in slice $s$, a render function $\mathcal{R}$ simulates the effect of a PSF on $f_{\theta}(\mathbf{x})$ based on the slice's acquisition geometry $g_s$.
The PSF may be approximated as an anisotropic Gaussian $\mathcal{N}(\mathbf{0}, \mathbf{\Sigma}^{\text{PSF}}_s)$, which under an implicit representation requires computationally costly Monte-Carlo sampling~\cite{xu2023nesvor}.
However, under a Gaussian representation of $f_{\theta}(\mathbf{x})$ this has an analytical solution, requiring only covariance addition~\cite{dannecker2026svr}:
\begin{equation}
    \hat{i}_v \, = \,
    \mathcal{R}(\mathbf{x}_v; f_{\theta}, g_s) \, = \,
    \sum_{n=1}^{N} c_n \, \frac{
         \eta_{n,s} \, G\big(\mathbf{x}_v;\, \boldsymbol{\mu}_n,\, \mathbf{\Sigma}_n + \mathbf{\Sigma}^{\text{PSF}}_s\big)}
       {\sum_{j=1}^{N} \eta_{j,s} \,
        G\big(\mathbf{x}_v;\, \boldsymbol{\mu}_j,\, \mathbf{\Sigma}_j + \mathbf{\Sigma}^{\text{PSF}}_s\big) + \delta} \, \, ,
\label{eq:psf}
\end{equation}
where $\eta_{n,s}=\sqrt{|\mathbf{\Sigma}_n|/|\mathbf{\Sigma}_n+\mathbf{\Sigma}^{\text{PSF}}_s|}$ accounts for the attenuation of each primitive's peak under blurring.
This makes Gaussian representations extremely efficient at modeling MR volumes.
We provide detailed formulations and validity analyses in Appendix~\ref{app:PSF_PoU}.

\paragraph{Flow matching.}
Flow matching~\cite{lipman2023flow} learns a velocity field $\mathbf{v}_{\psi}$ that transports samples $\mathbf{z}_0$ of a source distribution $p_0$ to a target distribution $p_1$ by integrating the ordinary differential equation (ODE) $d\mathbf{z}_t/dt=\mathbf{v}_{\psi}(\mathbf{z}_t,t,\mathbf{c})$ over $t\in[0,1]$, where $\mathbf{c}$ is an optional conditioning signal.
Conditional flow matching trains $\mathbf{v}_{\psi}$ without simulating this ODE. For endpoint samples $\mathbf{z}_0\sim p_0$ and $\mathbf{z}_1\sim p_1$, intermediate states and their target velocity are available in closed form along a linear path:
\begin{equation}
    \mathbf{z}_t=(1-t)\mathbf{z}_0+t\mathbf{z}_1,
    \qquad
    \mathbf{u}_t=\frac{d\mathbf{z}_t}{dt}=\mathbf{z}_1-\mathbf{z}_0.
    \label{eq:path}
\end{equation}
The velocity field is trained to regress the following target:
\begin{equation}
    \mathcal{L}_{\mathrm{FM}}(\psi)
    =\mathbb{E}_{t,\mathbf{z}_0,(\mathbf{z}_1,\mathbf{c})} \left[\left\|\mathbf{v}_{\psi}(\mathbf{z}_t,t,\mathbf{c})-\mathbf{u}_t\right\|_2^2\right].
    \label{eq:fm}
\end{equation}

% When the training pairs $(\mathbf{z}_1,\mathbf{c})$ are samples of a joint distribution $p(\mathbf{z}_1,\mathbf{c})$, the minimizer of Eq.~\eqref{eq:fm} transports $p_0$ to the posterior
% \begin{equation}
%     p(\mathbf{z}_1\mid\mathbf{c})
%     =\frac{p(\mathbf{c}\mid\mathbf{z}_1)\,p(\mathbf{z}_1)}{p(\mathbf{c})}.
%     \label{eq:posterior}
% \end{equation}
% The likelihood $p(\mathbf{c}\mid\mathbf{z}_1)$ is thus learned implicitly from paired data rather than specified.

% \todo{Rememove Hurenkind and move method to page 6, then results will also be at 7! This one sentence was already enough! }

\section{Method}
\label{sec:method}

While explicit Gaussian representations accelerate subject-specific fitting (Eq.~\eqref{eq:fitting}), the transport from $\theta^{(0)} \sim p_{\mathrm{init}}$ to $\theta^{(T)}$ is driven solely by observed voxels, without exploiting population-level knowledge. Across a population, the fitted endpoints define a target distribution $p_{\mathrm{fit}}$. We amortize this transport by learning a conditional velocity field $\mathbf{v}_{\psi}$ through Eq.~\eqref{eq:fm}:
\begin{equation}
    \mathbf{z}_0 \sim p_0
    \quad \xrightarrow{\;\mathbf{v}_{\psi}(\cdot,t,\mathbf{c}_{\mathcal{A}})\;}
    \quad \mathbf{z}_1 \sim p_{\psi}(\cdot\mid\mathbf{c}_{\mathcal{A}}),
\end{equation}
where $p_{\psi}$ approximates the conditional distribution $p_{\mathrm{fit}}(\cdot\mid\mathbf{c}_{\mathcal{A}})$. This replaces subject-specific optimization with population-informed
sampling while retaining acquisition-aware rendering (Eq.~\eqref{eq:psf}) without requiring backpropagation at inference.

\paragraph{Single-subject Gaussian fitting.}
\label{sec:targets}
Gaussian representations were fitted to all short-axis slices for 10,000 steps with an exponential decay learning rate schedule.
We used $\theta \in \mathbb{R}^{N \times d}$ ($N=1{,}024$ primitives, $d=10$ parameters each), resulting in 12\% compression relative to the mean number of subject voxels. 
The fitted representations $\theta^{(T)}$ of the training subjects are samples of the target distribution $p_{\mathrm{fit}}$, which our flow-matching prior learns to generate.
We refer the reader to Appendix~\ref{app:gaussian} for implementation and fitting details.

% \paragraph{Conditional Generative Model.}
% % Our model learns a conditional distribution over fitted Gaussian representations. 
% Let $\mathbf{z}_1\in\mathbb{R}^{N\times C}$ denote the standardized parameters of a target explicit representation, where $C$ is the number of parameters per primitive. We sample $\boldsymbol{\epsilon}\sim\mathcal{N}(\mathbf{0},\mathbf{I})$ and define the linear flow-matching path
% \begin{equation}
%     \mathbf{z}_t=(1-t)\boldsymbol{\epsilon}+t\mathbf{z}_1,
%     \qquad
%     \mathbf{u}_t=\mathbf{z}_1-\boldsymbol{\epsilon},
%     \qquad t\in[0,1].
% \end{equation}
% A conditional vector field $\mathbf{v}_{\theta}$ predicts the target velocity from the noisy representation, timestep and slice-conditioning tokens $\tau$. It is trained with
% \begin{equation}
%     \mathcal{L}_{\mathrm{FM}}(\theta)
%     =
%     \mathbb{E}_{t,\boldsymbol{\epsilon},\mathbf{z}_1,\tau}
%     \left[
%         \left\|
%         \mathbf{v}_{\theta}(\mathbf{z}_t,t,\tau)-\mathbf{u}_t
%         \right\|_2^2
%     \right].
%     \label{eq:fm}
% \end{equation}
% The conditioning tokens encode the intensity and three-dimensional acquisition geometry of each input slice, including its pixel positions, slice normal and thickness. During training, we randomly select a subset of the available SAX slices, varying the amount of spatial evidence provided to the model. The tokenisation and generative architecture are detailed in Appendix~\ref{app:implementation}.

\paragraph{Conditional generative model.}
We instantiate Eq.~\eqref{eq:fm} over Gaussian representations. We set the target $\mathbf{z}_1$ as the Gaussian parameters $\theta=\{\theta_n\}_{n=1}^{N}$ of a subject's fitted representation, treating each Gaussian $\theta_n$ as a token. 

Let $\mathcal{S}$ index a subject's full slice set, with images and acquisition geometries $\mathbf{y}=\{(I_s,g_s)\}_{s\in\mathcal{S}}$.
A tokenizer $\tau$ maps all slices to geometry-aware image tokens, $\mathbf{c}=\tau(\mathbf{y})=\{\mathbf{c}_s\}_{s\in\mathcal{S}}$.
During training, we retain only the tokens $\mathbf{c}_{\mathcal{A}}$ of a random subset of available slices $\mathcal{A}\subseteq\mathcal{S}$ (i.e.\ $\mathbf{c}_{\mathcal{A}}=\{\mathbf{c}_s\}_{s\in\mathcal{A}}\subseteq\mathbf{c}$) and hide those of the remaining hold-out slices $\mathcal{H}=\mathcal{S}\setminus\mathcal{A}$.
This variation in presented spatial evidence trains a single model to accommodate different levels of slice sparsity.

At inference, this allows the model to predict a conditional distribution $p_{\psi}(\mathbf{z}_1\mid\mathbf{c}_{\mathcal{A}})$ from any number of available slices $\mathcal{A}$.
This approximates the target distribution $p_{\mathrm{fit}}(\mathbf{z}_1\mid\mathbf{c}_{\mathcal{A}})$ of representations fitted to all slices $\mathcal{S}$.
Rendering maps this distribution into image space. However, the fitted-representation distribution is only a surrogate for the anatomical posterior $p(\mathcal{I}\mid\mathbf{c}_{\mathcal{A}})$, since the targets themselves interpolate between sparse acquisitions.
To account for permutation invariance, we pair noise and target Gaussians via Hungarian matching~\cite{kuhn1955hungarian}.
This simplifies transport paths without modifying sampling~\cite{klein2023equivariant}.
Architecture and training details can be found in Appendix~\ref{app:architecture}.

\paragraph{Photometric supervision.}
Since distinct Gaussian parameterizations may represent similar intensity fields, we additionally supervise their renders on the full set of slices $\mathcal{S} = \mathcal{A} \cup \mathcal{H}$, while only conditioning on the available slices ($\mathbf{c}_{\mathcal{A}}$):
\begin{equation}
    \mathcal{L}_{\mathrm{rend}}(\mathbf{z}) =
    \mathbb{E}_{v\in\mathcal{V}_{\mathcal{S}}}\Big[\big\|\hat{i}_v(\mathbf{z})-i_v\big\|_2^2\Big],
    \qquad
    \hat{i}_v(\mathbf{z}) =
    \mathcal{R}(\mathbf{x}_v; f_{\mathbf{z}}, g_s),
    \label{eq:render_loss}
\end{equation}
where $\mathcal{V}_{\mathcal{S}}$ are the voxels of all acquired slices $\mathcal{S}$ and $f_{\mathbf{z}}$ is the representation function with parameters $\mathbf{z}$.
The loss is computed on the predicted denoised endpoint $\hat{\mathbf{z}}_1$, giving the overall objective:
\begin{equation}
    \mathcal{L}(\psi) =
    \mathcal{L}_{\mathrm{FM}}(\psi) + \mathbb{E}_{t,\mathbf{z}_0,\mathbf{z}_1,\mathcal{A}}\big[\,\alpha(t)\,
        \mathcal{L}_{\mathrm{rend}}(\hat{\mathbf{z}}_1)\big],
    \qquad
    \hat{\mathbf{z}}_1 = \mathbf{z}_t + (1-t)\,\mathbf{v}_{\psi}(\mathbf{z}_t,t,\mathbf{c}_{\mathcal{A}})\, ,
    \label{eq:total_loss}
\end{equation}
where $\mathcal{L}_{\mathrm{FM}}$ is also conditioned on $\mathbf{c}_{\mathcal{A}}$.
Here $\alpha(t)=\alpha\,\min(1,\,t/0.9)^5$ increases the rendering weight over the flow time up to a maximum of $\alpha$~\cite{shabanov2026freerange}.
Since $\mathcal{L}_{\mathrm{rend}}$ includes the withheld slices $\mathcal{H}$, whose tokens the network never receives, the model is supervised on anatomy beyond its conditioning.

The two losses provide complementary supervision: flow matching learns the distribution of fitted parameter sets, while rendering supervision anchors their appearance to measured images, invariant to equivalent parameter decompositions. In Section~\ref{sec:uncertainty}, we investigate how their relative weighting $\alpha \in \mathbb{R}_{\geq 0}$ affects reconstruction fidelity, perceptual quality, and predictive variability.

\section{Experiments and Results}
\label{sec:experiments}

\subsection{Experimental Setup}
\label{sec:experimental_setup}

\paragraph{Dataset.}
Our dataset comprises SAX stacks, as well as LAX views for evaluation.
Slices had an in-plane resolution of 1.8\,-\,2.0\,mm and a thickness of 8\,mm, with SAX inter-slice spacing of 10\,mm. 
A cohort of 10,000/100/100 training/validation/testing subjects was curated from the UK-Biobank dataset.
%, by only selecting those with less than 10\,mm interslice breath-hold motion.
Subjects were aligned to a canonical world-space pose.
Sampling was restricted to a cylindrical region of 100\,mm radius, and only the end-diastolic frame was used.
We refer readers to Appendix~\ref{app:preprocessing} for further details.

\paragraph{Implementation details.}
All implicit and explicit baselines use the per-subject parameter budget of $12\,\%$ of the voxels in the sampling region of the full stack.
The exceptions are DMCVR and CaLID, which operate on the uncompressed voxel grid and are not intended for fair metric comparisons.
All methods were evaluated on one RTX A6000.
Appendices~\ref{app:gaussian}, \ref{app:architecture}, and \ref{app:gentraining} detail the Gaussian representation and rendering, generative architecture and conditioning, and training and sampling, respectively.
Unless otherwise stated, our model generates a single sample without guidance or subject-specific fitting.
Baseline evaluation protocols and configurations are provided in Appendix~\ref{app:evaluation} and \ref{app:baselines}.

\subsection{Reconstruction Quality and Amortized Inference}
\label{sec:heldout}

\begin{figure}[t]
\centering
\includegraphics[width=\linewidth]{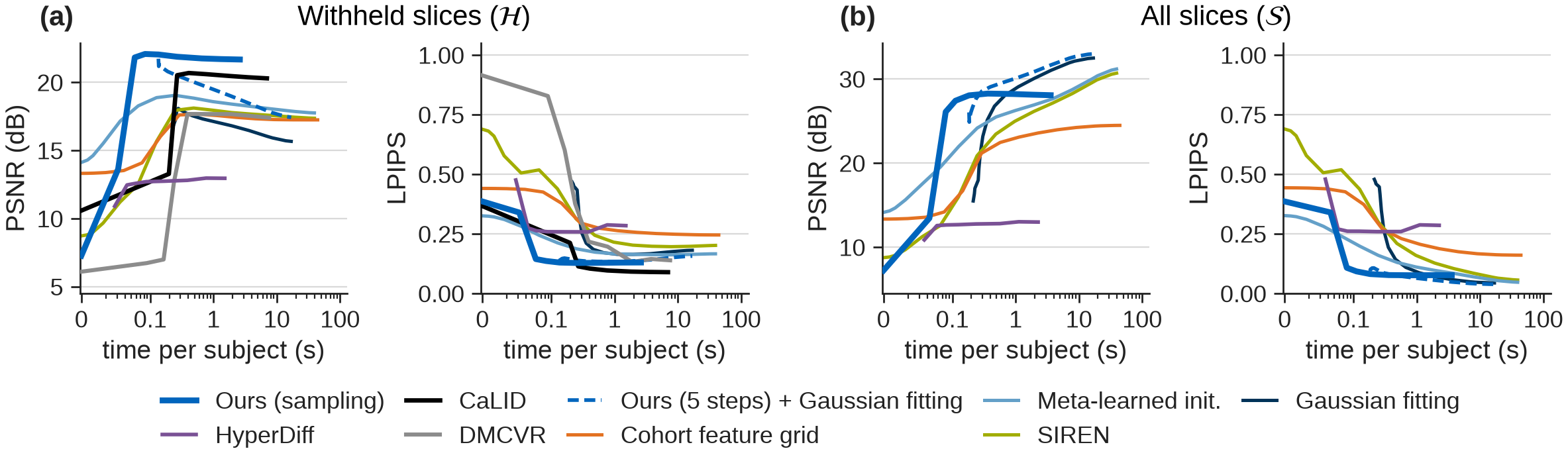}
\caption{Test set reconstruction quality (PSNR and LPIPS) vs.\ runtime. (a) Performance on withheld slices when only half are presented. (b) Performance when all slices are available. Dashed: semi-amortized refinement after a 5-step sample.}
\label{fig:time_quality}
\end{figure}

\paragraph{Reconstruction quality against compute.}
When fitting on all slices, Figure~\ref{fig:time_quality}(b) shows our method provides an initial representation estimate of $28.3$\,dB within $0.4$\,s without employing any reconstruction gradients.
While other methods eventually outperform this plateau, post-inference fitting allows our method to surpass every baseline, including plain Gaussian fitting.
Our priors thus offer metric gains on top of improving fitting speed.

When operating on a subset of slices (Figure~\ref{fig:time_quality}(a)), a common trend across all optimization-based baselines is that beyond an initial rise in performance, continued optimization degrades generalization to withheld slices.
At convergence, these baselines lose $0.4$--$2.4$\,dB relative to their respective optima.
In contrast, generative approaches perform no per-subject optimization. 
They sample from a learned prior conditioned on the available slices $\mathcal{A}$, preventing the degradation of withheld slice metrics due to overfitting.

On withheld slices, two sampling steps ($0.06$\,s) already yield $21.8$\,dB, above the optimum of the meta-learned prior ($19.1$\,dB) and CaLID ($20.7$\,dB). PSNR peaks after three steps ($22.1$\,dB, $0.08$\,s), while LPIPS keeps improving up to ten; we therefore use ten steps by default ($21.9$\,dB, $0.27$\,s; Table~\ref{tab:main_results}). These gains come from amortizing subject-specific optimization into population-level training, which removes backpropagation at inference. Fitting initialized from our samples keeps this advantage over plain Gaussian fitting.

% We attribute this speed to multiple reasons: 1) a more effective prior than existing approaches (meta-learning and shared decoders), 2) not having to perform backpropagation at inference and 3) no reliance on noisy reconstruction gradients (relative to optimization approaches), and 4) operating on compressed representations resulting on cheaper steps (relative to CaLID, DMCVR).

\paragraph{Quantitative results.}
To measure reconstruction of unobserved regions, we withhold every second SAX slice.
Models only operate on the observed slices $\mathcal{A}$ and render the resulting representation at the acquisition geometry of withheld slices $\mathcal{H}$.
As seen in Table~\ref{tab:main_results}, on withheld SAX slices, our method achieves the highest PSNR and SSIM, surpassing the strongest baseline by $1.28$\,dB.
DMCVR and CaLID operate on uncompressed voxel grids and therefore provide reference points for reconstruction quality without the imposed representation budget.
While CaLID surpasses our method in SAX perceptual metrics (LPIPS, FID), this ranking reverses on unseen long-axis views, where our method outperforms all baselines in both metrics.
We attribute this to the combination of geometry-aware Gaussian rendering and a learned volumetric prior.
In terms of LAX distortion metrics, we perform on par with or surpass other methods, although the relatively small differences may partly reflect inter-slice motion in the ground-truth data. Our PSNR advantage over CaLID further increases with input sparsity, reaching $2.4$ and $2.9$\,dB when providing every third and fourth SAX slice, respectively (Appendix~\ref{sec:sparsity}).

% \paragraph{Quantitative results.}
% To measure reconstruction of unobserved regions, we holdout every 2nd slice. 
% Models only operate on the observed slices $\mathcal{A}$ and render the resulting representation at the  acquisition geometry of withheld slices $\mathcal{H}$.
% As seen in Table~\ref{tab:main_results}, on withheld SAX slices, our method scores highest across all metrics, far surpassing every existing baseline.
% DMCVR and CaLID operate on uncompressed voxel grids and therefore provide reference points for reconstruction quality without the imposed representation budget.
% % The only close contender is CaLID, which operates under an unfair non-compressed advantage, scoring poorer under distortion metrics (PSNR, SSIM), but surpassing us under perceptual metrics (LPIPS, FID).
% On unseen long-axis views, our method far outperforms all baselines on perceptual metrics.
% We attribute this to Gaussian representation's improved geometry-aware rendering over implicit counter-parts, as well as our method's stronger prior.
% In terms of distortion metrics, we perform on-par or surpass other methods, although we believe the similar range of scores across all baselines may be an indication of inter-slice motion being present in the ground-truth data. 

\begin{table}[t]
\centering
\caption{Reconstruction of withheld SAX slices and unseen LAX acquisitions (100 test subjects, every 2nd SAX slice given).
Compression: reconstruction parameters relative to the pixels of the acquired stack. 
Best in bold, second best underlined.}
\label{tab:main_results}
\resizebox{\linewidth}{!}{%
\begin{tabular}{lc cccc@{\hskip 12pt}ccccccc c}
\toprule
& & \multicolumn{4}{c}{Withheld SAX slices} & \multicolumn{7}{c}{Long-axis views} & \\
\cmidrule(lr){3-6}\cmidrule(lr){7-13}
& & & & & & \multicolumn{4}{c}{PSNR $\uparrow$} & & & & \\
\cmidrule(lr){7-10}
Method & Compr. & PSNR $\uparrow$ & SSIM $\uparrow$ & LPIPS $\downarrow$ & FID $\downarrow$ & 2ch & 3ch & 4ch & all & SSIM $\uparrow$ & LPIPS $\downarrow$ & FID $\downarrow$ & Time $\downarrow$ \\
\midrule
Linear interpolation & none & 17.18 & 0.531 & 0.140 & \underline{41.3} & -- & -- & -- & -- & -- & -- & -- & $<$\,0.01\,s \\
\midrule
SIREN~\cite{sitzmann2020siren} & 12\,\% & 17.37 & 0.474 & 0.202 & 103.5 & 16.07 & 16.46 & 16.11 & 16.13 & 0.685 & 0.218 & 209.7 & 39\,s \\
Gaussian fitting~\cite{dannecker2026svr} & 12\,\% & 15.67 & 0.514 & 0.181 & 92.1 & 14.90 & 15.45 & 14.96 & 15.03 & 0.682 & 0.215 & 120.7 & 17\,s \\
\midrule
Meta-learned init.~\cite{nichol2018reptile} & 12\,\% & 17.76 & 0.508 & 0.166 & 95.6 & 16.20 & 16.68 & 16.24 & 16.28 & 0.699 & 0.191 & 182.1 & 39\,s \\
Cohort-wide decoders~\cite{park2019deepsdf} & 12\,\% & 17.25 & 0.500 & 0.245 & 104.6 & 16.20 & 16.46 & 16.29 & 16.24 & 0.685 & 0.274 & 163.4 & 44\,s \\
\midrule
HyperDiff~\cite{erkocc2023hyperdiffusion} & 12\,\% & 13.02 & 0.334 & 0.279 & 92.7 & 12.52 & 12.41 & 12.57 & 12.42 & 0.562 & 0.248 & 180.5 & \underline{0.39\,s} \\
DMCVR~\cite{dmcvr} & none & 17.67 & 0.550 & 0.196 & 79.5 & 16.07 & 16.73 & 15.92 & 16.13 & \underline{0.719} & 0.205 & 180.2 & 0.77\,s \\
CaLID~\cite{calid} & none & \underline{20.60} & \underline{0.738} & \textbf{0.096} & \textbf{36.5} & \textbf{16.71} & \underline{17.41} & \underline{16.49} & \underline{16.74} & \textbf{0.757} & \underline{0.178} & \underline{112.3} & 0.74\,s \\
\textbf{Ours} & 12\,\% & \textbf{21.88} & \textbf{0.751} & \underline{0.128} & 61.7 & \underline{16.64} & \textbf{17.60} & \textbf{16.67} & \textbf{16.85} & \textbf{0.757} & \textbf{0.160} & \textbf{90.1} & \textbf{0.27\,s} \\
\bottomrule
\end{tabular}}
\end{table}

\begin{figure}[t]
\centering
\includegraphics[width=\linewidth]{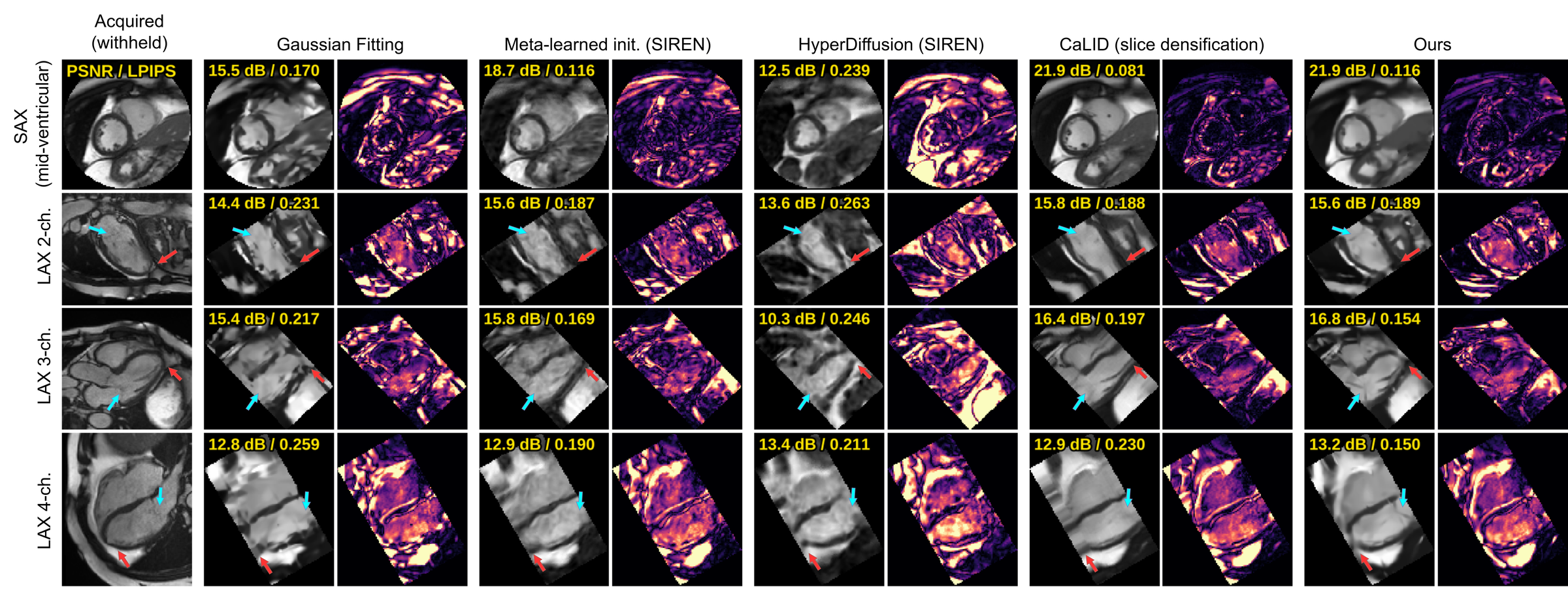}
\caption{Reconstruction of withheld SAX and 2-, 3- and 4-chamber LAX views. 
Methods only see every second SAX slice in the stack. For each method, rendered reconstructions and error maps are shown. 
Red arrows indicate the ventricular apex region. Blue arrows indicate ventricular valves.
% Long-axis images may not represent the true anatomy at the reconstructed plane due to inter-slice motion between acquisitions.
}
\label{fig:qualitative}
\end{figure}

\paragraph{Qualitative results.}
Figure \ref{fig:qualitative} visualizes reconstructions for withheld SAX and LAX slices.
% (models have never seen LAX geometries during training).
Plain Gaussian fitting produces interpolation artifacts due to its representation being blind to the sparsity of the training slices.
Meta-learned initializations allow a SIREN to minimally mitigate this issue.
On the generative side, 
% HyperDiffusion appears to struggle to model accurate posteriors, generating SIREN weights with unfaithful anatomies. We suspect this is due to the complex, globally-interconnected distribution of SIREN weights (see Appendix~\ref{app:hyperdiff}). 
CaLID produces faithful SAX reconstructions, but the nature of slice-densification disallows it from extrapolating beyond the available slices (Fig.~\ref{fig:qualitative} red arrows).
On the other hand, our approach does not suffer from any of these issues. 
We display faithful extrapolation capabilities (closed apices (red arrows)), as well as improved interpolation abilities (visible ventricular valves (blue arrows)).
For additional visualizations and sparsity settings, see Appendix~\ref{app:more_examples}.

\subsection{Reconstruction Ambiguity and the Perception-Distortion Trade-off}
\label{sec:uncertainty}

Since the true anatomy $\mathcal{I}$ is only partially observed during acquisition, it may be treated as a random draw from a distribution over plausible anatomies.
The true posterior $p(\mathcal{I}\mid \mathbf{y})$ characterizes the anatomies consistent with the acquired imaging slices $\mathbf{y}=\{(I_s,g_s)\}_{s\in\mathcal{S}}$, with pointwise mean $\mathbf{m}$ and covariance $\mathbf{C}$.
A generative method samples representation $f_\mathbf{z} \sim q(f_\mathbf{z}\mid \mathbf{y})$ from an approximate posterior $q$ with pointwise mean $\hat{\mathbf{m}}$ and covariance $\hat{\mathbf{C}}$.
As a representation $f_\mathbf{z}$ depends on $\mathcal{I}$ only through $\mathbf{y}$, the two are conditionally independent, and the expected squared error decomposes as:
\begin{equation}
  \mathbb{E}\big[\,\|\mathcal{I}-f_\mathbf{z}\|^2 \,\big|\, \mathbf{y}\,\big]
  \quad = \quad
  \underbrace{\|\mathbf{m}-\hat{\mathbf{m}}\|^2}_{\text{squared bias}}
  \quad + \quad
  \underbrace{\,\,\vphantom{\|}\operatorname{tr}\hat{\mathbf{C}}\,\,}_{\mathclap{\text{prediction variance}}}
  \qquad\, + \qquad\,
  \underbrace{\,\,\vphantom{\|}\operatorname{tr}\mathbf{C}\,\,}_{\mathclap{\text{irreducible uncertainty}}}
  \quad.
  \label{eq:bias_variance}
\end{equation}
The irreducible term $\operatorname{tr}\mathbf{C}$ captures the uncertainty in the unobserved regions of $\mathcal{I}$ and lower-bounds the expected error of any estimator.
At their respective optima, both a distortion-driven and a perception-driven model are unbiased ($\hat{\mathbf{m}}=\mathbf{m}$), so they differ only in the prediction variance.
Optimizing for low distortion (large $\alpha$ in Eq.~\ref{eq:total_loss}) yields the lowest possible error through the deterministic posterior mean ($\hat{\mathbf{C}}=\mathbf{0}$), but collapses the ambiguity into a single average that loses realism and is uninformative about uncertainty.
Optimizing for perceptual quality (small $\alpha$) yields an ideal posterior sample ($q=p$, hence $\hat{\mathbf{C}}=\mathbf{C}$), but incurs exactly twice the minimum error~\cite{blau2018perception}.
% Notably, the error is minimized by $\hat{\mathbf{C}}=\mathbf{0}$ irrespective of $\mathbf{C}$, so distortion alone cannot assess whether the predicted variance is calibrated.

\begin{figure}[t]
\centering
\includegraphics[width=\linewidth]{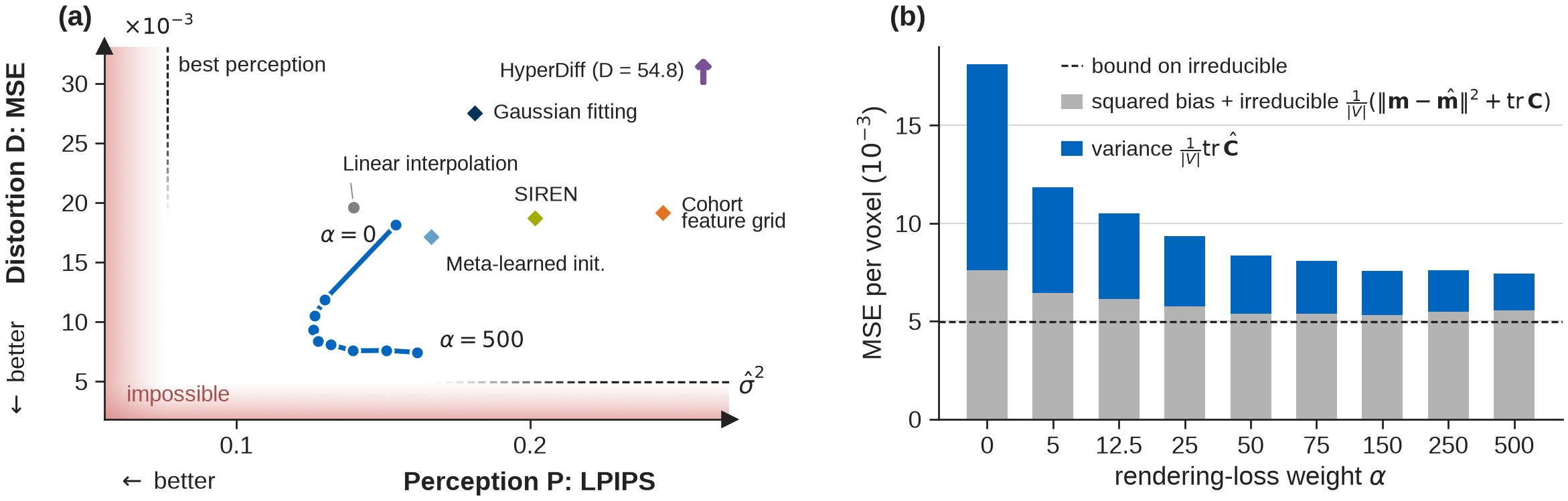}\\[2pt]
\caption{The rendering-loss weight $\alpha$ controls sample variance and distortion. 
(a) LPIPS vs.\ single-sample MSE on withheld slices across $\alpha$.
(b) MSE decomposed into sample variance 
%$\tfrac{1}{|\mathcal{V}_\mathcal{H}|}\operatorname{tr}\hat{\mathbf{C}}$ 
and remainder (Equation~\eqref{eq:bias_variance}).
}
\label{fig:variability}
\end{figure}

\begin{figure}[h]
\centering
\includegraphics[width=\linewidth]{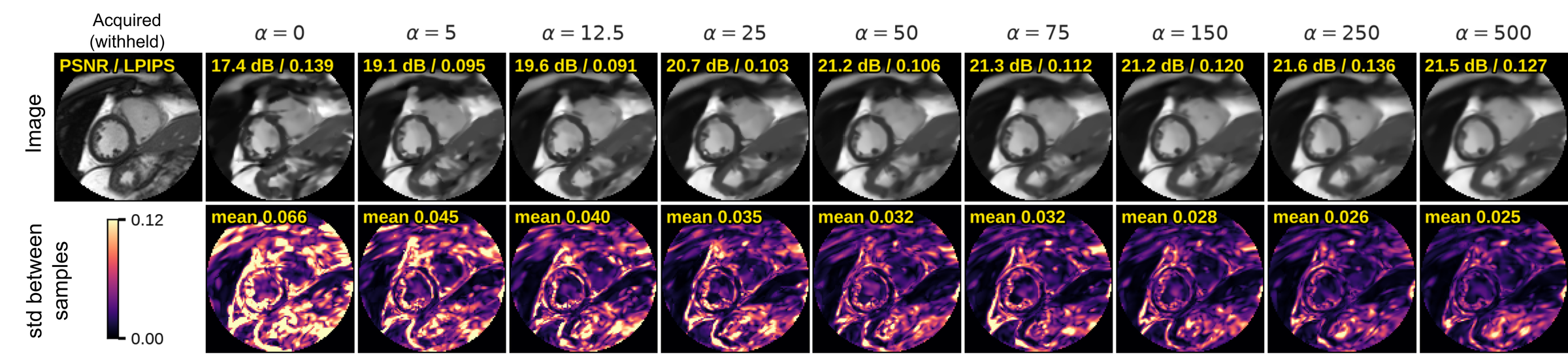}
\caption{Qualitative visualizations for each training-time $\alpha$ weight. Top: reconstruction of withheld slices. Bottom: standard deviation maps.}
\label{fig:qualitative_variability}
\end{figure}
\paragraph{Evaluation.}
We investigate the effect of reconstruction loss weight by training on a spectrum of $\alpha$ values.
As seen in Figure~\ref{fig:variability}(a), increasing $\alpha$ initially improves both distortion and perceptual quality, before exhibiting the expected perception-distortion trade-off, whereby larger $\alpha$ weights yield lower distortion at the expense of perceptual quality.
We also measure the effect of growing $\alpha$ on each trained model's variance across voxel samples of withheld slices ($\tfrac{1}{|\mathcal{V}_{\mathcal{H}}|}\operatorname{tr}\hat{\mathbf{C}}$) (Fig.~\ref{fig:variability}(b)).
Notably, the initial reduction in MSE exceeds that explained by variance contraction alone, indicating a reduction in squared bias.
We attribute this to insufficient conditioning under pure parameter-space supervision, which photometric supervision mitigates by directly enforcing image-space fidelity.
As the rendering weight $\alpha$ further increases, predictive variance diminishes and the total error approaches a plateau, consistent with a transition towards a central estimate.

We also observe similar trends qualitatively as the rendering loss is increasingly weighted.
Figure~\ref{fig:qualitative_variability} showcases example reconstructions and voxel-wise standard deviation maps for withheld slices.
We observe how under larger values of $\alpha$, reconstructions become blurrier but exhibit higher PSNR and lower variance.
On the other hand, lower rendering weights during training lead to higher predictive variability and sharper anatomical details, albeit at the expense of subject-specific reconstruction fidelity.

\section{Discussion and Conclusion}
\label{sec:discussion}

We presented a conditional flow-matching prior over explicit Gaussian representations that reconstructs a continuous cardiac volume from sparse short-axis slices.
On withheld slices it exceeds the strongest baseline by $1.3$\,dB PSNR. 
Our approach is also aware of acquisition geometry, being able to render unseen long-axis views at a realistic slice profile and surpassing every baseline.
We further showed that a flow-matching prior generates representations $63\times$ faster than optimization-based Gaussian fitting, and $144\times$ faster compared to implicit counterparts. 

Furthermore, we showed that the rendering-loss weight $\alpha$ plays two roles.
Small weights improve conditioning on the input slices, reducing bias and improving perceptual quality.
Larger weights narrow sample variability towards a central estimate, trading perceptual quality for lower distortion.
The weight thus offers training-time control between sharper, more variable samples and smoother, lower-error reconstructions.

\paragraph{Limitations and future work.}
Our training targets are per-subject fits to sparse slices, so the learned distribution is a surrogate for the anatomical posterior. 
Future work will explore learning the prior directly from the acquired slices through the differentiable renderer, removing the dependence on targets obtained by per-subject reconstruction-based optimization.
We further model a single cardiac phase from short-axis input only.
Extending the prior to cine sequences and long-axis conditioning would enable functional analysis.
% Jointly fitting short- and long-axis views with per-slice alignment would give targets that are better constrained between slices.
Finally, the perception-distortion operating point is fixed at training time and the sample spread is not calibrated.
Conditioning the model on $\alpha$ and calibrating its spread against withheld slices would provide inference-time control and more usable uncertainty estimates.

\clearpage  % Acknowledgements, references, and appendix do not count toward the page limit
\midlacknowledgments{
This work is funded by the Munich Center for Machine Learning.
This research has been conducted using the UK Biobank Resource under Application Number 87802.} 

\section*{LLM usage disclosure}
Manuscript was human-written, with minimal LLM usage to alter wording of sentences and check on grammar and mathematical notation. 
The code repository was developed using Claude Code with substantial human verification on critical implementation details.

\bibliography{main}

%% ========================= Appendix: implementation details ===============
\newpage
\appendix

\section{Implementation Details}
\label{app:implementation}

\subsection{Data outline}
\label{app:dataset}
\subsubsection{Dataset curation}

We utilize the UK-Biobank~\cite{UKBBshowcase} to build a subject cohort of cardiac magnetic resonance (CMR) cine slice sets.
Out of the total $50{,}000$ subjects, we selected subjects that had both a short-axis (SAX) cine slice stack and all three long-axis (LAX) views (2-, 3-, and 4-chamber). 

We further filter subjects with severe acquisition imaging artifacts.
Because some SAX stacks fail to capture the entirety of the ventricles, we employ a publicly-available convolutional segmentation network (nn-UNet) trained by \citet{ugurlu2025cardiac} to detect the basal-most and apical-most SAX slices in the stack.
Because 2D convolutional networks are prone to noisy false positives in basal and apical regions, we set a minimum threshold of 100 voxels to determine a successful detection of the ventricle.
We use these segmentations to standardize the anatomical window of SAX stacks by trimming pre-basal and post-apical slices (for subjects with wide stack windows) or by discarding subjects with stack windows too narrow to encompass the whole left ventricle.

Finally, we utilize the algorithm of~\citet{stolt2024intensity} to perform intensity-based motion correction using pair-wise SAX-LAX intersection intensities.
Our aim is to select subjects with the least original interslice motion. 
As such, we select the top $10{,}200$ subjects with the lowest total corrected motion, but keeping the original acquisition parameters.

\subsubsection{Data statistics}
SAX stacks had a final slice count of 7\,-\,12 slices.
Both SAX and LAX slices had in-plane pixel spacings of 1.8\,-\,2.0\,mm.
On the other hand, slice thickness was 8.0\,mm for SAX slices, while LAX slices had a thickness of 6.0\,mm.
Spacing between short-axis slices was 10.0\,mm.
Within the selected 10,200 subjects, the maximum inter-slice motion computed by the algorithm in \citet{stolt2024intensity} was 7\,mm translation and $4^\circ$ rotation.

\subsubsection{Preprocessing}
\label{app:preprocessing}

The subject cohort was split into 10,000 training, 100 validation, and 100 testing subjects.
For every subject we used only the end-diastolic frame of each SAX or LAX slice. 

Next we utilized the segmentations produced by \citet{ugurlu2025cardiac} to orient all subjects into a standard canonical pose.
First, we obtained the middle ventricular slice in the SAX stack.
Then, we defined a line connecting the left ventricular blood pool (LVBP) center of mass and the right ventricular blood pool (RVBP) center of mass.
We then rotated all subjects such that the LVBP $\to$ RVBP vector aligns with the world-space x-axis.
Next, we rotated all subjects such that the normal vector to the mid-ventricular slice aligns with the world-space z-axis.
Finally, we define the heart's septum by finding the point along the LVBP $\to$ RVBP line where the center of the left-ventricular myocardium is reached, shifting this point to the world-space origin.

When fitting and evaluating the explicit and implicit representations, we restrict the sampling to a cylindrical $100\,\mathrm{mm}$ radius region around the septum.
The height of this cylinder extends parallel to the mid-ventricular SAX slice normal vector and extends $8\,\mathrm{mm}$ beyond the basal-most and apical-most slices. 
Since MR intensities have no absolute scale, we clip at the $99.5$th percentile and scale to a $[0,1]$ range.

\subsection{Gaussian parameterization details}
\label{app:gaussian}

\subsubsection{World-space parameterization}
%% [NOTATION] previous version (commented out):
% Each Gaussian primitive consists of $\theta_i=(\boldsymbol{\mu}_i,\mathbf{\Sigma}_i,c_i)$, where
% $\boldsymbol{\mu}_i\in\mathbb{R}^3$ is its center,
% $\boldsymbol{\Sigma}_i\in\mathbb{R}^{3\times3}$ is its covariance, and $c_i$ is its scalar MR intensity. 
% We guarantee covariance positive definiteness by parameterizing through its Cholesky factor, $\mathbf{\Sigma}_i = \mathbf{L}_i\mathbf{L}_i^\top$, where $\mathbf{L}_i \in \mathbb{R}^{3\times3}$ is lower-triangular with a softplus-activated diagonal. 
% Each Gaussian primitive is thus parameterized as
% $(\boldsymbol{\mu}_i,\mathbf{d}_i,\boldsymbol{\ell}_i,c_i)$, where $\mathbf{d}_i \in \mathbb{R}^{3}$ is the diagonal elements of $\mathbf{L}_i$ and $\mathbf{\ell}_i \in \mathbb{R}^{3}$ the off-diagonal elements.
% Each primitive thus totals 10 learnable parameters.
%% [NOTATION] corrected version:
Each Gaussian primitive consists of $\theta_n=(\boldsymbol{\mu}_n,\mathbf{\Sigma}_n,c_n)$, where
$\boldsymbol{\mu}_n\in\mathbb{R}^3$ is its center,
$\mathbf{\Sigma}_n\in\mathbb{R}^{3\times3}$ is its covariance, and $c_n$ is its scalar MR intensity.
We guarantee covariance positive definiteness by parameterizing its inverse, the precision, through its lower-triangular Cholesky factor, $\mathbf{\Sigma}_n^{-1} = \mathbf{L}_n\mathbf{L}_n^\top$ with $\mathbf{L}_n \in \mathbb{R}^{3\times3}$. The diagonal of $\mathbf{L}_n$ is bounded by a sigmoid to primitive scales between $0.5$ and $40$\,mm, its off-diagonal entries are bounded by a $\tanh$, and the intensity is passed through a softplus.
Each Gaussian primitive is thus parameterized by ten raw parameters: its center $\boldsymbol{\mu}_n$, the raw diagonal and off-diagonal entries $\mathbf{d}_n \in \mathbb{R}^{3}$ and $\boldsymbol{\ell}_n \in \mathbb{R}^{3}$ of $\mathbf{L}_n$, and a raw intensity, each mapped through the bounding functions above.
Each primitive thus totals $d=10$ learnable parameters. 
% Standardized per channel over the training set, they form the rows of $\mathbf{z}$; the decoding operator $\mathcal{D}$ of Sec.~\ref{sec:method} inverts the standardization and applies the bounding functions, $\theta=\mathcal{D}(\mathbf{z})$.
Standardized per channel over the training set, these parameters form the rows of $\mathbf{z}$.
We denote by $\mathcal{D}$ the decoding operator that inverts this standardization and applies the bounding functions above, such that $\theta=\mathcal{D}(\mathbf{z})$.

%% [NOTATION] previous version (commented out):
% In contrast to the scale-rotation factorization commonly used in Gaussian splatting~\cite{3dgs}, this parameterization is minimal and unconstrained.
% Its six covariance parameters match the six degrees of freedom of $\mathbf{\Sigma}_i$, with one fewer parameter than a scale vector with a quaternion, and it requires no quaternion normalization.
%% [NOTATION] corrected version:
In contrast to the scale-rotation factorization commonly used in Gaussian splatting~\cite{3dgs}, this parameterization is minimal, and its raw parameters are unconstrained.
Its six covariance parameters match the six degrees of freedom of $\mathbf{\Sigma}_n$, with one fewer parameter than a scale vector with a quaternion, and it requires no quaternion normalization.

\subsubsection{\texorpdfstring{$k$}{k}-nearest Gaussians vs slice splatting}
\label{app:splat_vs_knn}
While most literature uses a $k$-nearest Gaussian formulation to evaluate the representation~\cite{dannecker2026svr,zhang2025imageGS,stolt2026implicit}, we notice cardiac data has few enough slices per subject to enter a region of accuracy/speed trade-off where splatting begins to be slightly more efficient.

The $k$-nearest renderer, used by~\citet{dannecker2026svr,stolt2026implicit}, evaluates each sampled voxel from its
$k$ nearest Gaussians, found with a spatially-partitioned index that is rebuilt every $50$ optimization steps as the centers move.
On the other hand, slice splatting instead projects every Gaussian onto every acquired slice plane.
Since convolving a Gaussian with the Gaussian slice profile only adds the PSF covariance ($\mathbf{\Sigma}_n+\mathbf{\Sigma}^{\text{PSF}}_s$), each primitive becomes a closed-form 2D Gaussian splatted to the plane.
The pixel's intensity is then the sum over all $N$ Gaussians.
A splatting step thus costs $\mathcal{O}(NB)$ for $B$ sampled pixels and needs no neighbor search.
Instead, a $k$-nearest step costs $\mathcal{O}(kB)$ (plus negligible index rebuild costs), nearly independent of $N$.

\begin{figure}[h]
  \centering
  \includegraphics[width=\linewidth]{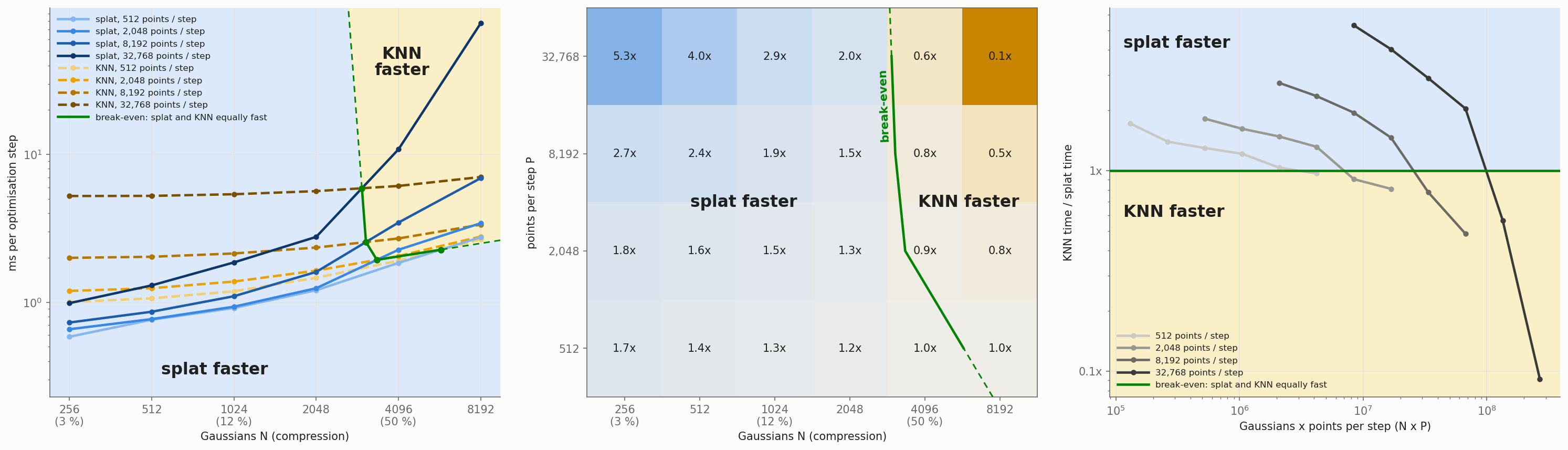}
%% [NOTATION] previous version (commented out):
%   \caption{Speed boundaries (green line) for slice splatting over K-nearest rendering. Left: training step duration (in milliseconds) over the number of Gaussians $N$ for various point batch sizes. Middle: Speed-up matrix showing points per step vs number of Gaussians $N$. Right: Splatting speed-up over the splatting workload $N \times P$, for various batch sizes.}
%% [NOTATION] corrected version:
  \caption{Speed boundaries (green line) for slice splatting over $k$-nearest rendering. Left: training step duration (in milliseconds) over the number of Gaussians $N$ for various point batch sizes. Middle: Speed-up matrix showing points per step vs number of Gaussians $N$. Right: Splatting speed-up over the splatting workload $N \times B$, for various batch sizes.}
  \label{fig:splat_vs_knn}
\end{figure}

Cardiac short-axis acquisition stacks have only 7--12 thick slices, so the field is only ever evaluated on a few planes.
In this regime the dense, fully parallel sum outpaces the neighbor gathers, scattered gradients and index rebuilds of the $k$-nearest renderer.
As seen in Fig.~\ref{fig:splat_vs_knn}, at 8192 pixels per step, splatting is $2.7\times$ and $1.5\times$ faster at our 12\,\% compression budgets (1024 Gaussians). 
We therefore use splatting as our default rendered across all main experiments.

These test were performed using $k=32$ nearest primitives $\mathcal{K}(\mathbf{x}_v)$ for each voxel.
This is thus a computational approximation $f^{(k)}_{\theta}\approx f_{\theta}$ of the field over all $N$ primitives.
Nonetheless, these results show that $k$-nearest renderer is therefore still preferable for most dense volumetric data or many Gaussians, where locality pays off.
Beyond speed in few-slice settings, full splatting renders the exact sum over all Gaussians, whereas $k$-nearest truncation may leave distant Gaussians unconstrained.

\subsubsection{Additive and partition-of-unity weighting}
\label{app:weighting}

\paragraph{Additive weighting.}
In the majority of applications, Gaussian representations take the form of a linear superposition of primitives. As introduced by \cite{zhang2024gaussianimage}, the spatial function takes the form:
\begin{equation}
f^{\text{add}}_{\theta}(\mathbf{x}) =
\sum_{n=1}^{N} c_n\, G(\mathbf{x}; \boldsymbol{\mu}_n, \mathbf{\Sigma}_n)\, ,
\qquad 
G(\mathbf{x}; \boldsymbol{\mu}_n, \mathbf{\Sigma}_n) = \exp\!\big(-\tfrac{1}{2}(\mathbf{x}-\boldsymbol{\mu}_n)^\top \mathbf{\Sigma}_n^{-1} (\mathbf{x}-\boldsymbol{\mu}_n)\big) \, .
\label{eq:additive}
\end{equation}
Here $c_n$ acts as an \emph{amplitude}: the field value at a point is the sum of all overlapping contributions.
%% [NOTATION] previous version (commented out):
% The model is linear in $\{c_j\}$, each primitive receives a gradient $\partial f / \partial c_j = g_j(\mathbf{x})$ that is independent of its neighbours, and regions not covered by any primitive naturally decay to zero.
%% [NOTATION] corrected version:
The model is linear in $\{c_n\}$, each primitive receives a gradient $\partial f / \partial c_n = G(\mathbf{x}; \boldsymbol{\mu}_n, \mathbf{\Sigma}_n)$ that is independent of its neighbors, and regions not covered by any primitive naturally decay to zero.

While this natural decay to zero may appear as a useful inductive bias for CMR due to vast air regions having zero signal, these regions are often cropped out of the modeling process.
More importantly, the drawback of additive weighting schemes is that intensity is entangled with geometry.
The predicted value depends on the local density and overlap of neighboring primitives, and $c_n$ alone does not reveal the intensity of the tissue at $\boldsymbol{\mu}_n$.
In particular, a homogeneous region cannot be represented exactly, and must be approximated by a careful tiling of primitives, with residual ripple wherever the tiling is uneven.

\paragraph{Partition-of-unity (PoU) weighting.}
Following observations by \cite{zhang2025imageGS}, a natural trend in images is the presence of homogeneous regions. 
As such, the Gaussian kernels can be normalized so that they form a partition of unity:
\begin{equation}
f^{\text{PoU}}_{\theta}(\mathbf{x}) = \sum_{n=1}^{N} c_n\,w_n(\mathbf{x}), \qquad
w_n(\mathbf{x}) = \frac{G(\mathbf{x}; \boldsymbol{\mu}_n,\mathbf{\Sigma}_n)} {\sum_{j=1}^{N} G(\mathbf{x}; \boldsymbol{\mu}_j,\mathbf{\Sigma}_j) + \delta},
\label{eq:app_pou}    
\end{equation}

where $\delta$ is a small constant for numerical stability.
Neglecting $\delta$, the weights satisfy $w_n(\mathbf{x}) \ge 0$ and $\sum_n w_n(\mathbf{x}) = 1$, so $f^{\text{PoU}}_{\theta}(\mathbf{x})$ is a convex combination of the intensities of the nearby primitives.
% (a Nadaraya--Watson kernel regressor with learnable, anisotropic kernels).
This has three consequences.
First, the output is bounded such that $\min_n c_n \le f^{\text{PoU}}_{\theta}(\mathbf{x}) \le \max_n c_n$, and $c_n$ now is the \emph{intensity} of the tissue around $\boldsymbol{\mu}_n$ rather than an amplitude.
Second, intensity is decoupled from primitive density. The kernels only determine the relative influence of each primitive, so altering primitives refines the geometry without altering the intensity scale.
Third, primitives \emph{compete} rather than accumulate.
The gradient with respect to a kernel response,
\begin{equation}
\frac{\partial f^{\text{PoU}}_{\theta}(\mathbf{x})}{\partial G(\mathbf{x}; \boldsymbol{\mu}_n, \mathbf{\Sigma}_n)}
= \frac{c_n - f^{\text{PoU}}_{\theta}(\mathbf{x})}{\sum_{j=1}^{N} G(\mathbf{x}; \boldsymbol{\mu}_j, \mathbf{\Sigma}_j) + \delta},
\end{equation}
vanishes wherever a primitive agrees with the current prediction.
Furthermore, transitions between tissues are placed where the kernels of neighbouring primitives cross.
The sharpness of an edge is thus governed by the ratio of kernels rather than by their individual width, allowing sharp boundaries to be represented by comparatively large primitives.

While PoU-weighting is effective at modeling intensities, $f^{\text{PoU}}_{\theta}$ is no longer linear in the primitives, and the original analytical properties of the additive representations are lost.
As discussed in Appendix~\ref{app:PSF_PoU}, this loss of linearity means that the closed-form renderer is only an approximation of the exact PSF convolution.

%% ========================= Appendix: weighting ablation ===============
\paragraph{Weighting scheme ablation.}
\label{app:weighting_ablation}

We compare the partition of unity (PoU,
Eq.~\eqref{eq:app_pou}) and additive (Eq.~\eqref{eq:additive}) weighting schemes, each fitted from an image-based and from a
random initialization, at $N \in \{256, 1024, 4096\}$ primitives ($3$, $12$ and $50\,\%$ of the voxel count).

\begin{figure}[h]
  \centering
  \includegraphics[width=\linewidth]{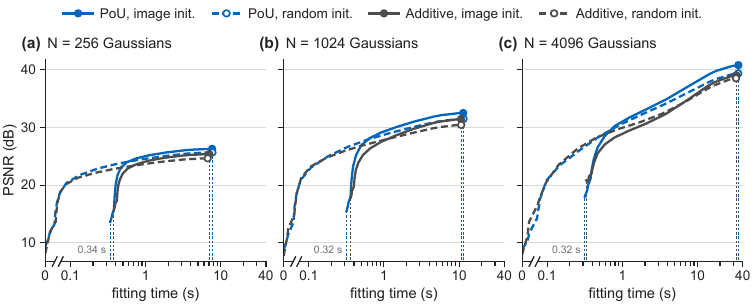}
  \caption{Optimization time against reconstruction PSNR while fitting all SAX slices. Median over $100$ validation subjects. Image-initialization takes $\sim$0.32 seconds, but converges faster and consistently achieves higher PSNR than random initializations.}
  \label{fig:weighting_curves}
\end{figure}

\begin{figure}[h]
  \centering
  \includegraphics[width=\linewidth]{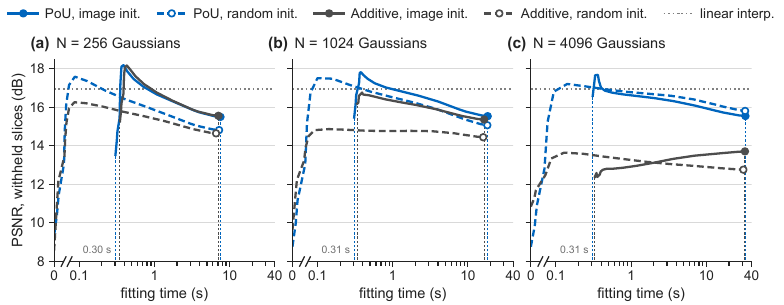}\\[2pt]
  \caption{Optimization time against reconstruction PSNR for held-out slices (1 of every 2 slices held out). Median over $100$ validation subjects. Image-initialization takes $\sim$0.32 seconds, but converges faster and consistently achieves higher PSNR than random initializations.}
  \label{fig:weighting_holdout}
\end{figure}

All four variants are fitted per subject on the $100$ validation subjects under the same fitting setup as described in the main method section~\ref{sec:method}. 
The additive method uses the renderer described in Equation~\ref{eq:psf_additive} as discussed in Appendix~\ref{app:PSF_PoU}.
The image-based initialization places the primitives according to the acquired image~\cite{zhang2025imageGS}.
Each configuration is fitted under two settings: 1) the full stack (Figure~\ref{fig:weighting_curves}), as well as 2) holding out every second slice (Figure~\ref{fig:weighting_holdout}).

As seen in Figure~\ref{fig:weighting_curves}, PoU weighting consistently scores $0.5-1.7dB$ higher reconstruction PSNR metrics than the additive counterparts across all number of primitives tested. 
For both weighting schemes, image-based initializations takes $\sim$0.32 seconds and starts $5-10dB$ PSNR higher than random initializations.
The random initialization recovers this difference within the first second of optimization, but throughout the fitting process, image-based initializations consistently remain $0.6$ to $1.4$\,dB above random initializations.

We also perform experiments on held-out slices. Figure~\ref{fig:weighting_holdout} shows optimization curves with PSNR results for slices that were never presented during fitting. 
For fewer numbers of primitives, Gaussian representations perform better than linear interpolation.
However, due to the strictly local nature of additive Gaussian schemes, with $N=4096$ and $N=1024$ Gaussians, additive representations perform worse than naive linear interpolation.
Only in the PoU setting, PSNR metrics at their optimum are higher than linear interpolation.
However, across both schemes, the longer the primitives are fitted to the given slices, the worse they describe the unseen space between them.

Overall, at equal cost, PoU provides the best results both on acquired and held-out slices.
We also find that PoU provides more stable behavior across hyper-parameter choices.
Given these results, we chose to use PoU weighting for our main experiments.

\subsubsection{Point-spread function (PSF) formulation}
\label{app:PSF}

\paragraph{Acquisition model.}
An acquired voxel $v$ does not record the continuous intensity at its center $\mathbf{x}_v$, instead it integrates the underlying signal over a neighbourhood described by the Point Spread Function (PSF)~\cite{Kuklisova2012, Rousseau2005},
%% [NOTATION] previous version (commented out):
% \begin{equation}
% i_v \;=\; \int f_{\mathcal{I}}(\mathbf{x}, t, \mathbf{h}) \, \mathrm{PSF}_s(\mathbf{x} - \mathbf{x}_v) \, d\mathbf{x}\,,
% \label{eq:psf_integral}
% \end{equation}
%% [NOTATION] corrected version:
\begin{equation}
i_v \;=\; \int \mathcal{I}(\mathbf{x}) \, \mathrm{PSF}_s(\mathbf{x} - \mathbf{x}_v) \, d\mathbf{x}\,,
\label{eq:psf_integral}
\end{equation}
where $s$ indexes the slice containing voxel $v$. In 2D multi-slice MRI the PSF is separable in the frame of the slice. 
%% [NOTATION] previous version (commented out):
% In-plane, the signal is sampled in a finite window of $k$-space, so the PSF along each in-plane axis is a sinc function, $\mathrm{sinc}(x / r)$, with $r$ the pixel size. Through-plane, the PSF is the slice-selection profile of the excitation pulse, ideally a rectangle of the slice thickness $r_z$ and in practice a smooth, bell-shaped profile.
%% [NOTATION] corrected version:
In-plane, the signal is sampled in a finite window of $k$-space, so the PSF along each in-plane axis is a sinc function, $\mathrm{sinc}(x / \Delta_x)$, with $\Delta_x$ the pixel size along that axis. Through-plane, the PSF is the slice-selection profile of the excitation pulse, ideally a rectangle of the slice thickness $\Delta_z$ and in practice a smooth, bell-shaped profile.

\paragraph{Gaussian approximation.}
The sinc function is impractical as a forward model: it has infinite support, negative side lobes, and cannot be sampled as a probability density. 
Following~\cite{Kuklisova2012, xu2023nesvor}, we keep its main lobe only and approximate the PSF by an anisotropic Gaussian whose Full-Width at Half-Maximum (FWHM) is set per axis. 
In the coordinate-frame of slice $s$:
%% [NOTATION] previous version (commented out):
% \begin{equation}
% \mathbf{D_s} = \mathrm{diag}\!\left( \left(\frac{r_x}{\kappa}\right)^{2}, \left(\frac{r_y}{\kappa}\right)^{2}, \left(\frac{r_z}{\kappa}\right)^{2} \right),
% \qquad \kappa = 2\sqrt{2\ln 2} \approx 2.355,
% \label{eq:psf_cov_local}
% \end{equation}
% with $r_x, r_y$ the in-plane pixel size and $r_z$ the slice thickness. 
%% [NOTATION] corrected version:
\begin{equation}
\mathbf{D}_s = \mathrm{diag}\!\left( \left(\frac{\Delta_x}{\kappa}\right)^{2}, \left(\frac{\Delta_y}{\kappa}\right)^{2}, \left(\frac{\Delta_z}{\kappa}\right)^{2} \right),
\qquad \kappa = 2\sqrt{2\ln 2} \approx 2.355,
\label{eq:psf_cov_local}
\end{equation}
with $\Delta_x, \Delta_y$ the in-plane pixel size and $\Delta_z$ the slice thickness. 

%% [NOTATION] previous version (commented out):
% The main lobe of $\mathrm{sinc}(x/r)$ has a FWHM of $\approx 1.2\,r$, while our Gaussian approximation uses the slightly narrower $r$. 
% The side lobes of the sinc alternate in sign and largely cancel when integrated against a smooth signal, so their net contribution is small and little is lost by omitting them.
% Through-plane, the Gaussian with FWHM $r_z$ replaces the slice profile, matching its width at half maximum.
% Relative to an ideal rectangular profile of thickness $r_z$, the two unit-area profiles overlap by $76\%$.
%% [NOTATION] corrected version:
The main lobe of $\mathrm{sinc}(x/\Delta_x)$ has a FWHM of $\approx 1.2\,\Delta_x$, while our Gaussian approximation uses the slightly narrower $\Delta_x$. 
The side lobes of the sinc alternate in sign and largely cancel when integrated against a smooth signal, so their net contribution is small and little is lost by omitting them.
Through-plane, the Gaussian with FWHM $\Delta_z$ replaces the slice profile, matching its width at half maximum.
Relative to an ideal rectangular profile of thickness $\Delta_z$, the two unit-area profiles overlap by $76\%$.
The Gaussian therefore integrates over a somewhat wider slab than the ideal profile.

%% [NOTATION] previous version (commented out):
% For the UK Biobank short-axis cine protocol ($r_x = r_y = 1.8$\,mm, $r_z = 8$\,mm) this gives standard deviations of $0.76$\,mm in-plane and $3.40$\,mm through-plane. 
% When rendering long-axis slices for evaluation, we instead use their reported slice thickness ($r_z = 6$\,mm).
%% [NOTATION] corrected version:
For the UK Biobank short-axis cine protocol ($\Delta_x = \Delta_y = 1.8$\,mm, $\Delta_z = 8$\,mm) this gives standard deviations of $0.76$\,mm in-plane and $3.40$\,mm through-plane. 
When rendering long-axis slices for evaluation, we instead use their reported slice thickness ($\Delta_z = 6$\,mm).

Since slices of different orientations are blurred along their own axes, the covariance is expressed in world coordinates as:
\begin{equation}
\mathbf{\Sigma}^{\text{PSF}}_s = \mathbf{R}_s\, \mathbf{D}_s\, \mathbf{R}_s^{\top} ,
\label{eq:psf_cov_world}
\end{equation}
where $\mathbf{R}_s$ is the rotation between the world coordinate system and the image coordinate system of slice $s$.

\subsubsection{PSF validity under PoU weighting}
\label{app:PSF_PoU}
For an additive-weighted Gaussian field, the closed form is exact due to convolution being linear in the primitives.
Writing the additive field as $f^{\text{add}}_{\theta}(\mathbf{x}) = \sum_{n=1}^{N} c_n\, G(\mathbf{x}; \boldsymbol{\mu}_n, \mathbf{\Sigma}_n)$ and convolving each kernel with the PSF $\phi_s = \mathcal{N}(\mathbf{0}, \mathbf{\Sigma}^{\text{PSF}}_s)$ gives
\begin{equation}
\hat{i}^{\text{add}}_v
= (f^{\text{add}}_{\theta} * \phi_s)(\mathbf{x}_v)
= \sum_{n=1}^{N} c_n\, \eta_{n,s}\, G\big(\mathbf{x}_v; \boldsymbol{\mu}_n, \mathbf{\Sigma}_n + \mathbf{\Sigma}^{\text{PSF}}_s\big),
\qquad
\eta_{n,s} = \sqrt{\frac{|\mathbf{\Sigma}_n|}{|\mathbf{\Sigma}_n + \mathbf{\Sigma}^{\text{PSF}}_s|}} \;\le 1 \, .
\label{eq:psf_additive}
\end{equation}
Each primitive keeps its mean, but its covariance is inflated by that of the PSF.
Since convolution with a normalized PSF preserves each primitive's integral, its peak is attenuated by $\eta_{n,s}$.

Under PoU weighting (neglecting the stability constant $\delta$) the field of Eq.~\eqref{eq:pou} is
\begin{equation}
f^{\text{PoU}}_{\theta}(\mathbf{x}) = \frac{\sum_{n=1}^{N} c_n\, G(\mathbf{x}; \boldsymbol{\mu}_n, \mathbf{\Sigma}_n)}{\sum_{j=1}^{N} G(\mathbf{x}; \boldsymbol{\mu}_j, \mathbf{\Sigma}_j)} .
\label{eq:pou_ratio}
\end{equation}
We denote its denominator as the local kernel mass,
\begin{equation}
M(\mathbf{x}) = \sum_{j=1}^{N} G(\mathbf{x}; \boldsymbol{\mu}_j, \mathbf{\Sigma}_j) ,
\label{eq:kernel_mass}
\end{equation}
so that the PoU field is the additive field divided by the kernel mass, $f^{\text{PoU}}_{\theta} = f^{\text{add}}_{\theta} / M$.

Substituting the PoU field for $\mathcal{I}$ in Eq.~\eqref{eq:psf_integral}, the exact prediction for a voxel is the PSF-weighted average of the field around $\mathbf{x}_v$:
\begin{equation}
\bar{i}^{\,\text{PoU}}_v
= (f^{\text{PoU}}_{\theta} * \phi_s)(\mathbf{x}_v)
= \int \frac{f^{\text{add}}_{\theta}(\mathbf{x})}{M(\mathbf{x})}\, \phi_s(\mathbf{x}_v - \mathbf{x})\, d\mathbf{x} .
\label{eq:pou_exact}
\end{equation}
This has no closed form, since the integrand is a ratio of two sums of Gaussians.
The renderer of Eq.~\eqref{eq:psf} instead blurs numerator and denominator separately.
Both $f^{\text{add}}_{\theta}$ and $M$ are sums of Gaussians, so each convolves in closed form by Eq.~\eqref{eq:psf_additive}:
\begin{equation}
\hat{i}^{\text{PoU}}_v
= \frac{\big(f^{\text{add}}_{\theta} * \phi_s\big)(\mathbf{x}_v)}{\big(M * \phi_s\big)(\mathbf{x}_v)}
= \frac{\sum_{n=1}^{N} c_n\, \eta_{n,s}\, G\big(\mathbf{x}_v; \boldsymbol{\mu}_n, \mathbf{\Sigma}_n + \mathbf{\Sigma}^{\text{PSF}}_s\big)}
       {\sum_{j=1}^{N} \eta_{j,s}\, G\big(\mathbf{x}_v; \boldsymbol{\mu}_j, \mathbf{\Sigma}_j + \mathbf{\Sigma}^{\text{PSF}}_s\big)} .
\label{eq:psf_pou_identity}
\end{equation}
This is the rendered intensity $\hat{i}_v$ of the main text.
It takes the ratio of the blurred sums, $\hat{i}^{\text{add}}_v / (M * \phi_s)(\mathbf{x}_v)$, rather than the blur of the ratio $\bar{i}^{\,\text{PoU}}_v$.

To compare the two, let $\mathbb{E}_v[\,\cdot\,]$ and $\mathrm{Cov}_v(\cdot,\cdot)$ denote expectation and covariance over positions $\mathbf{x} \sim \mathcal{N}(\mathbf{x}_v, \mathbf{\Sigma}^{\text{PSF}}_s)$, so that $(g * \phi_s)(\mathbf{x}_v) = \mathbb{E}_v[g]$ for any function $g$.
Using $f^{\text{add}}_{\theta} = f^{\text{PoU}}_{\theta}\, M$, the exact intensity is $\mathbb{E}_v[f^{\text{PoU}}_{\theta}]$ and the rendered one is $\mathbb{E}_v[f^{\text{PoU}}_{\theta} M] / \mathbb{E}_v[M]$, hence
\begin{equation}
\hat{i}^{\text{PoU}}_v - \bar{i}^{\,\text{PoU}}_v
= \frac{\mathbb{E}_v[f^{\text{PoU}}_{\theta}\, M]}{\mathbb{E}_v[M]} - \mathbb{E}_v[f^{\text{PoU}}_{\theta}]
= \frac{\mathrm{Cov}_v\big(f^{\text{PoU}}_{\theta},\, M\big)}{\mathbb{E}_v[M]} ,
\label{eq:psf_pou_gap}
\end{equation}
which is non-zero in general.
The rendered intensity is therefore still a weighted average of the field $f^{\text{PoU}}_{\theta}$ over the PSF support, but with the PSF re-weighted by the kernel mass $M$.
The two coincide when the field $f^{\text{PoU}}_{\theta}$ or the kernel mass $M$ is constant over the PSF support, i.e.\ when $\nabla f^{\text{PoU}}_{\theta} = \mathbf{0}$ or $\nabla \log M = \mathbf{0}$ throughout it.
They agree approximately when either gradient is small: $\nabla f^{\text{PoU}}_{\theta} \approx \mathbf{0}$ in homogeneous tissue, and $\nabla \log M \approx \mathbf{0}$ where the Gaussian primitives cover the PSF support evenly.
They differ where intensity and kernel mass change together within the PSF support, i.e.\ where both gradients are non-zero and aligned.
An example of this would be a tissue boundary along the slice normal with more primitives on one side, where the prediction would be drawn towards the denser side.

\paragraph{Validity as a forward model.}
Although $\hat{i}^{\text{PoU}}_v$ and $\bar{i}^{\,\text{PoU}}_v$ differ, the renderer remains a physically meaningful acquisition model.
Eq.~\eqref{eq:psf_pou_gap} shows that both are averages of the same field $f^{\text{PoU}}_{\theta}$ around $\mathbf{x}_v$: the exact intensity under the PSF density $\phi_s$, and the rendered one under the density proportional to $M\,\phi_s$.
Both densities are non-negative, normalized, and concentrated around $\mathbf{x}_v$, so the two intensities can differ by at most the variation of $f^{\text{PoU}}_{\theta}$ within the effective PSF support.
Equivalently, the blurred weights in Eq.~\eqref{eq:psf_pou_identity} remain non-negative and sum to one (up to $\delta$), so $\hat{i}^{\text{PoU}}_v$ is a convex combination of the intensities $\{c_n\}$ and the intensity scale is preserved under blurring.

\paragraph{Conditions for validity.}
The gap $\hat{i}^{\text{PoU}}_v - \bar{i}^{\,\text{PoU}}_v$ between the rendered and the exact intensity (Eq.~\eqref{eq:psf_pou_gap}), is governed by the extent of the primitives relative to the PSF.
Expanding $f^{\text{PoU}}_{\theta}$ and $M$ to first order around $\mathbf{x}_v$ in Eq.~\eqref{eq:psf_pou_gap} gives
\begin{equation}
\hat{i}^{\text{PoU}}_v - \bar{i}^{\,\text{PoU}}_v
\;\approx\;
\nabla f^{\text{PoU}}_{\theta}(\mathbf{x}_v)^{\top}\, \mathbf{\Sigma}^{\text{PSF}}_s\, \nabla \log M(\mathbf{x}_v) .
\label{eq:psf_pou_first_order}
\end{equation}
Both gradients are at most of order $1/\sigma_{\min}$, with $\sigma_{\min}$ being the smallest extent of the local primitives along a given direction.
Along a direction with PSF standard deviation $\sigma_{\text{PSF}}$, the gap is therefore at most of order $(\sigma_{\text{PSF}}/\sigma_{\min})^2$ times the local intensity contrast, and the renderer is accurate whenever the primitives are large relative to the PSF.
In ideal conditions, this holds under typical representation-fitting settings for two reasons.

First, the extent of the primitives is commonly constrained or regularized to prevent shrinking below a threshold.
Data sampled at a spacing $\Delta$ cannot constrain structure finer than about $\Delta$, so primitives narrower than the voxel spacing encode nothing identifiable, and a lower bound of that order loses no information.
% For a PSF with a full width at half maximum of one voxel, $\sigma_{\text{PSF}}\approx 0.42\,\Delta$, and a lower bound of one to two voxels limits the factor $(\sigma_{\text{PSF}}/\sigma_{\min})^2$ to $0.18$ and $0.05$, respectively.

Second, representation fitting is commonly under a compressed setting.
With fewer primitives than voxels, each primitive accounts for many voxels.
At a parameter budget such as ours of $12\,\%$ of the voxel count at $d=10$ parameters per primitive, this roughly leads to $83$ voxels per Gaussian on average.
The typical primitive is then far larger than the lower bound.

However, a reasonable argument is to claim these assumptions might not always hold, especially in settings where reconstruction fidelity is desired.
The lower bound has to hold along every direction in which the field is blurred, which might be restrictive for anisotropic acquisitions.
In thick-slice imaging the through-plane PSF is several times wider than the in-plane one (over four times for $8$\,mm slices with $1.8$\,mm pixels in typical cine CMR acquisitions).
Therefore, primitives that aim to become small enough to capture in-plane detail, may end up becoming narrower than the PSF along the slice normal.
%and the gap concentrates at tissue boundaries that cross the slice thickness.
Primitives that are narrow in-plane but elongated along the slice normal avoid this for a single slice orientation, but not when the same representation is rendered through slices of different orientations.
In that case, resolving fine in-plane detail and keeping the renderer accurate through-plane become competing requirements.

Nonetheless, even in situations where primitives become too small relative to the PSF, the structural incentives of PoU representations can keep the renderer accurate.
By Eq.~\eqref{eq:psf_pou_first_order}, the gap is non-zero only at tissue boundaries across which the kernel mass is unbalanced.
In a PoU representation, however, an intensity boundary lies where the weights of primitives with different intensities are equal.
Representing a boundary accurately thus requires primitives on both sides.
We therefore expect the kernel mass to be balanced across boundaries, i.e.\ $\nabla \log M \approx \mathbf{0}$ exactly where $\nabla f^{\text{PoU}}_{\theta}$ is largest, which suppresses the gap where it would otherwise be greatest.

\paragraph{Renderer cost.}
Evaluating $\bar{i}^{\,\text{PoU}}_v$ exactly would require Monte-Carlo sampling of Eq.~\eqref{eq:pou_exact}, as for implicit representations~\cite{xu2023nesvor}: drawing $Q$ positions $\mathbf{x}^{(q)} \sim \mathcal{N}(\mathbf{x}_v, \mathbf{\Sigma}^{\text{PSF}}_s)$ per voxel and averaging the field over them, $\bar{i}^{\,\text{PoU}}_v \approx \tfrac{1}{Q}\sum_{q=1}^{Q} f^{\text{PoU}}_{\theta}(\mathbf{x}^{(q)})$.
This multiplies the cost of every render by $Q$ and makes the optimization gradients stochastic, with a variance that decays only as $1/Q$.
The analytical renderer needs a single evaluation per voxel and is noise-free, which is what makes PSF-aware fitting of Gaussian representations efficient.

\subsubsection{Generative Model Details}
\label{app:architecture}

\paragraph{Transformer backbone.}
Our backbone is a diffusion transformer (DiT)~\cite{peebles2023dit}. The transformer jointly processes the $N$ primitive tokens, 32 learned register tokens~\cite{darcet2024registers} and slice-conditioning tokens using self-attention and adaptive layer-normalization timestep conditioning~\cite{peebles2023dit}. The architecture uses 12 blocks, width 768 and 12 attention heads, with $157.9$\,M parameters in the transformer and $1.0$\,M in the slice conditioner.

We treat each Gaussian primitive as one token. The ten raw
parameters of each primitive are standardized per channel
using the mean and standard deviation over the training set.
The resulting noisy parameters $\mathbf{z}_t$ are projected
to the transformer width by a linear layer. For rendering,
$f_{\mathbf{z}}$ denotes the representation obtained after
decoding, i.e., $f_{\mathbf{z}} \equiv
f_{\mathcal{D}(\mathbf{z})}$.

Every block applies self-attention over the full sequence, followed by a GEGLU feed-forward network~\cite{shazeer2020glu} with expansion factor 4. Queries and keys are normalized per head~\cite{henry2020qknorm} with RMSNorm~\cite{zhang2019rmsnorm}. The flow time is embedded with 256
sinusoidal features and a two-layer MLP; from this embedding each block predicts the scale, shift and residual gate of its adaptive layer normalization, initialized to zero so that every block starts as the identity. A final adaptive layer normalization and a zero-initialized linear layer map each primitive token to its 10 output channels, the predicted velocity $\mathbf{v}_\psi$. Register tokens and slice-conditioning tokens are discarded at the output. We do not use classifier-free guidance~\cite{ho2022cfg}.

\paragraph{Conditioning.}
During training, we uniformly sample a conditioning slice count from $\{1,\ldots,12\}$ per batch and select the available slices $\mathcal{A}\subseteq\mathcal{S}$ without replacement for each subject.
Subjects with fewer slices use their full stack, with padded tokens masked in attention.
The rendering loss $\mathcal{L}_{\mathrm{rend}}$ supervises all slices $\mathcal{S}$.

The acquisition geometry $g_s$ of slices $s\in S$ is encoded per pixel by a map $\Gamma(g_s)\in\mathbb{R}^{128\times128\times7}$, whose seven channels hold the world-space position (three), slice normal (three) and slice thickness (one) of each pixel.
We concatenate intensity and geometry channels and embed them jointly as patches~\cite{dosovitskiy2021vit}:
\begin{equation}
    \mathbf{c}_{s,p} =
    \operatorname{Proj}\left(
    \operatorname{LN}(\mathbf{W}[I_s\Vert\Gamma(g_s)]_p)
    \Vert E_{\mathrm{pos}}(p)\right),
    \label{eq:patch_embed}
\end{equation}
where $\Vert$ denotes channel concatenation, $[\cdot]_p$ extracts the $p$-th $P\times P$ patch ($P=8$), $\mathbf{W}$ is a linear patch embedding, $\operatorname{LN}$ is layer normalization, $E_{\mathrm{pos}}$ is a 32-channel 2D sinusoidal positional encoding, and $\operatorname{Proj}$ is a linear projection to the transformer width.
Each slice contributes 256 tokens $\mathbf{c}_s=\{\mathbf{c}_{s,p}\}_{p=1}^{256}$, giving a maximum sequence length of $N+32+12\cdot256=4128$.

\paragraph{Hungarian Noise Pairing}
\label{app:hungarian}

Since the target $\mathbf{z}_1 \in \mathbb{R}^{N \times d}$ is an unordered set of Gaussians, independent coupling induces unnecessarily long and crossing transport paths. For each training sample, we solve the linear assignment problem
\begin{equation}
    \pi^\star = \arg\min_{\pi\in\mathfrak{S}_N}
    \sum_{n=1}^{N}
    \big\|\boldsymbol{\mu}_{1,n}-
    \boldsymbol{\mu}_{0,\pi(n)}\big\|_2^2.
    \label{eq:hungarian}
\end{equation}
where $\boldsymbol{\mu}_{1,n}$ and $\boldsymbol{\mu}_{0,n}$
are the target and noise centers in millimeters, and
$\mathfrak{S}_N$ is the set of permutations of $N$ elements.
We permute all channels of $\mathbf{z}_0$ according to the
assignment before computing the interpolant and target velocity
(Eq.~\eqref{eq:path}).

The expectation in Eq.~\eqref{eq:fm} is thus taken over coupled
rather than independent pairs, preserving both marginal
distributions over sets. With a permutation-equivariant
transformer, inference remains unchanged and requires only
i.i.d.\ Gaussian noise~\cite{klein2023equivariant,song2023equifm}.

The exact assignment costs $\mathcal{O}(N^3)$ and, despite parallel CPU precomputation, reduces training throughput by $15$--$35\%$ at $N=1{,}024$. 
We therefore use balanced $k$-d tree partitioning of targets and noise and solve assignments exactly within blocks of at most $b$ points~\cite{kuhn1955hungarian}, reducing the cost to $\mathcal{O}(N b^2)$ plus partitioning overhead.

\begin{table}[t]
\centering
\caption{Ablation of the model components on the test set (100 subjects, every other short-axis slice withheld, no guidance).}
\label{tab:ablation}
\resizebox{\linewidth}{!}{%
\begin{tabular}{@{}llccc@{\hskip 12pt}ccc@{\hskip 12pt}ccc@{}}
\toprule
 & & \multicolumn{3}{c}{Observed SAX} & \multicolumn{3}{c}{Withheld SAX} & \multicolumn{3}{c}{LAX} \\
\cmidrule(lr){3-5}\cmidrule(lr){6-8}\cmidrule(l){9-11}
 & Change & PSNR $\uparrow$ & LPIPS $\downarrow$ & FID $\downarrow$ & PSNR $\uparrow$ & LPIPS $\downarrow$ & FID $\downarrow$ & PSNR $\uparrow$ & LPIPS $\downarrow$ & FID $\downarrow$ \\
\midrule
(a) & DINOv2 image tokens                  & 15.01 & 0.196 & 108.0 & 15.00 & 0.196 & 104.9 & 13.66 & 0.213 & 114.7 \\
(b) & + acquisition geometry               & 15.92 & 0.182 & 106.4 & 15.79 & 0.187 & 103.9 & 14.07 & 0.205 & 112.9 \\
(c) & DINOv2 $\rightarrow$ patch embedding & 16.77 & 0.169 & 102.7 & 16.25 & 0.178 & 101.5 & 14.34 & 0.199 & 111.0 \\
(d) & + 3D RoPE                            & 18.28 & 0.151 & 102.5 & 16.61 & 0.175 & 104.0 & 14.68 & 0.200 & 109.7 \\
(e) & + photometric terms                  & 27.70 & 0.102 & 67.5 & \textbf{21.97} & 0.150 & 72.1 & \textbf{17.16} & \textbf{0.162} & \textbf{85.9} \\
(f) & + hungarian matching                 & \textbf{28.80} & \textbf{0.081} & \textbf{55.6} & 21.71 & \textbf{0.130} & \textbf{63.0} & 16.78 & \textbf{0.162} & 89.0 \\
\bottomrule
\end{tabular}}
\end{table}

\subsubsection{Generative Transformer Training and Inference Details}
\label{app:gentraining}

\paragraph{Training configuration.}
Training times are sampled from a logit-normal distribution \cite{esser2024sd3},
$\mathrm{logit}(t)\sim\mathcal{N}(0,1)$. The model is trained using the combined flow-matching~\cite{lipman2023flow} and rendering objective in Eq.~\eqref{eq:total_loss} with an effective batch size of $128$ and a learning rate of $10^{-4}$. We use exponential moving average model weights with decay 0.9999. We draw $\mathbf{z}_0\sim p_0=\mathcal{N}(0,\mathbf{I})$ before Hungarian pairing. Its default time weighting $\alpha(t)$ (Eq.~\eqref{eq:total_loss}) follows~\cite{shabanov2026freerange}, with a maximum of $\alpha=50$ unless stated otherwise.

We optimize with AdamW~\cite{loshchilov2019adamw} ($\beta_1=0.9$, $\beta_2=0.999$, weight decay $0.01$). The learning rate is warmed up linearly over the first $20{,}000$ steps and then held constant, and gradients are clipped to a global norm of $5$. The transformer runs in bfloat16 mixed precision, and the losses are computed in single precision. The reported model was trained for $500{,}000$ steps on four NVIDIA H100 GPUs (32 examples per GPU), which took about six days.

\paragraph{Inference and sampling.}
Unless stated otherwise, we generate a single sample using five uniform Euler steps, starting from
$\mathbf{z}_0\sim p_0$, without photometric guidance ($\lambda=0$). All results use the exponential moving average weights.

%% ========================= Appendix: more comparisons ===============
\section{Additional Results}
\label{app:comparisons}

\subsection{Robustness to the Number of Input Slices}
\label{sec:sparsity}

\begin{figure}[h]
\centering
\includegraphics[width=\linewidth]{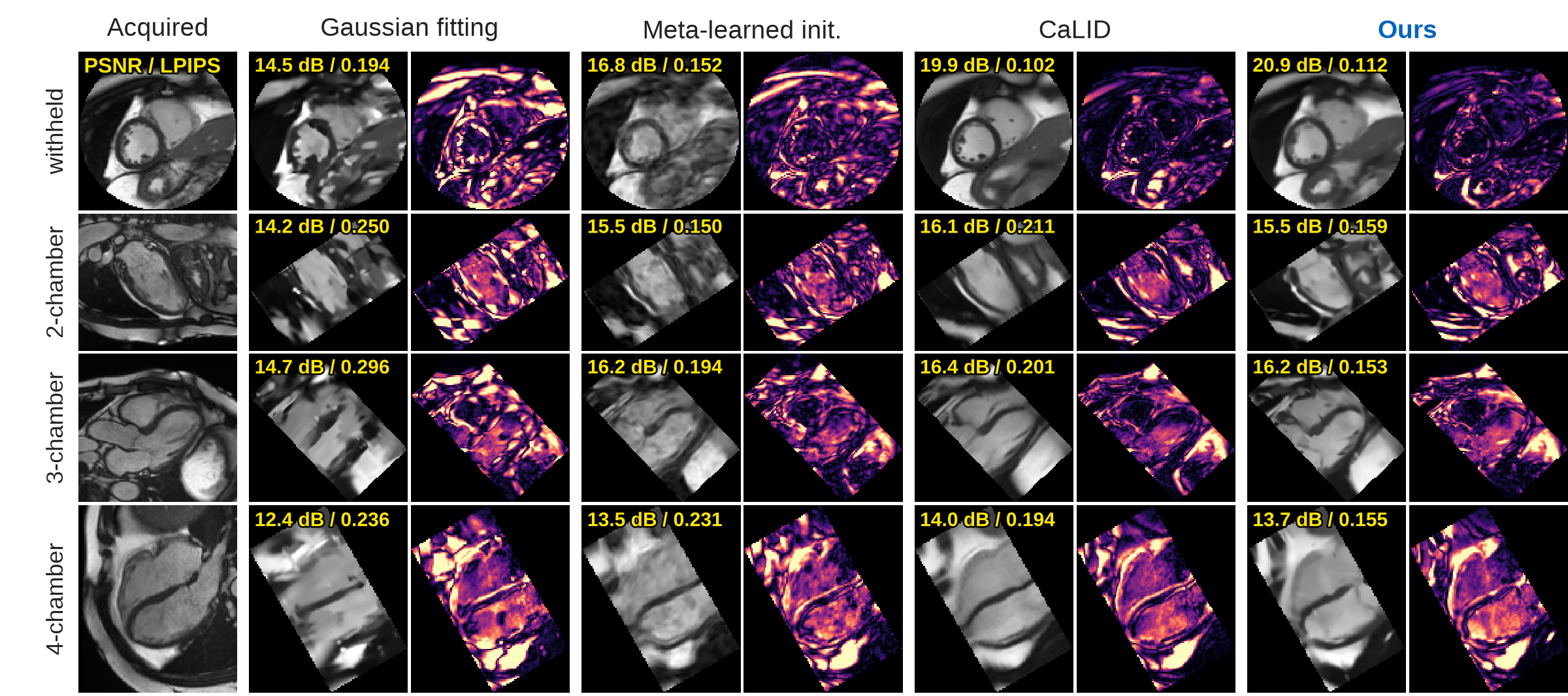}
\caption{Reconstruction of withheld SAX and 2-, 3- and 4-chamber LAX views. 
Methods only see every \underline{\emph{third}} SAX slice in the stack. For each method, rendered reconstructions and error maps are shown.}
\label{fig:sparsity_qualitative_3}
\end{figure}

\begin{figure}[h]
\centering
\includegraphics[width=\linewidth]{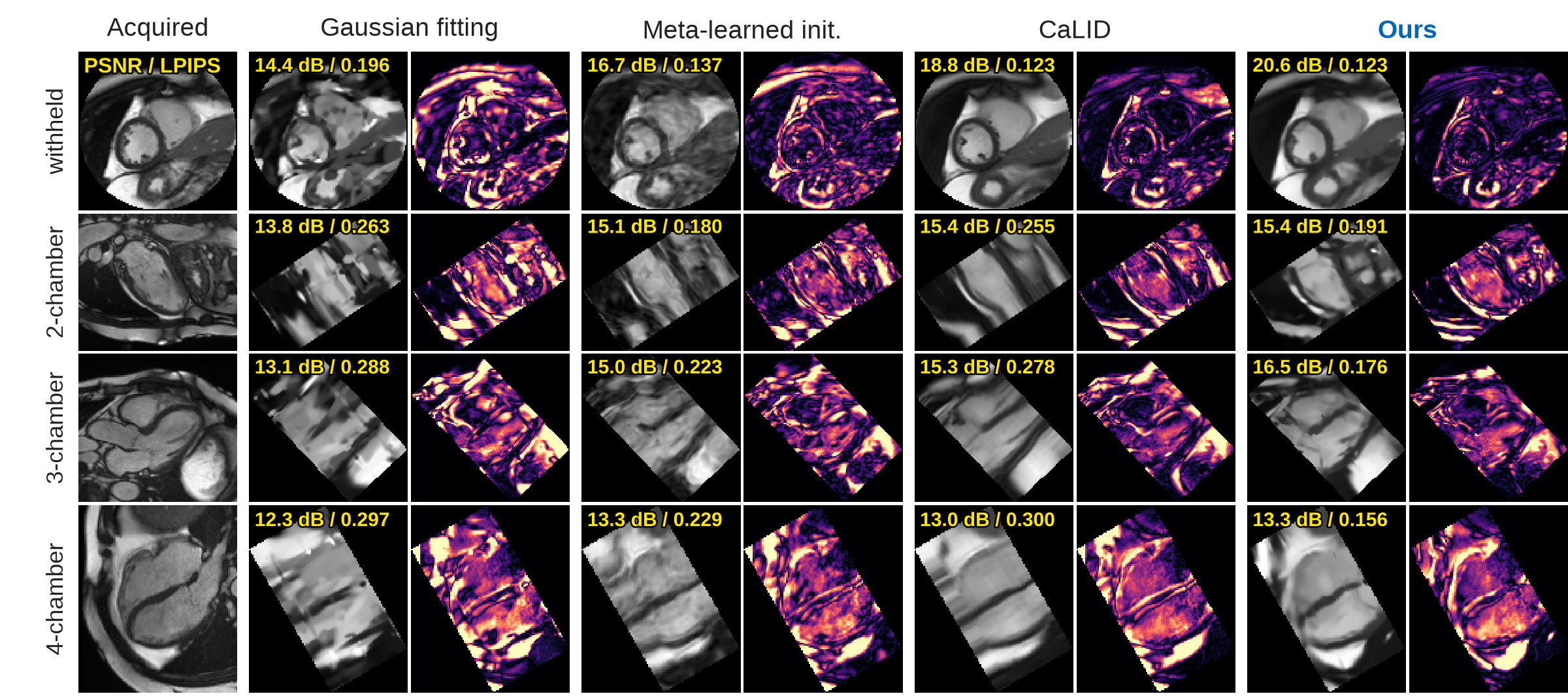}
\caption{Reconstruction of withheld SAX and 2-, 3- and 4-chamber LAX views. 
Methods only see every \underline{\emph{fourth}} SAX slice in the stack. For each method, rendered reconstructions and error maps are shown.}
\label{fig:sparsity_qualitative_4}
\end{figure}

Because the model is trained on random slice counts, our model handles any
number of input slices. Following the hold-out protocol, we give every $r$-th slice, $r\in\{2,3,4\}$, i.e.\ observed slices $20$, $30$ and $40\,\mathrm{mm}$ apart, and score the slices that were removed and the long-axis views (Table~\ref{tab:sparsity_full}). With few gaps, neighboring slices carry most of the information: interpolation remains competitive with the optimization-based baselines, and CaLID, which generates the slice between two neighbors, is at its best. As the gaps grow, all methods lose quality, with ours being the most stable in performance. CaLID keeps the better LPIPS and FID on the withheld slices at every $r$ since it has no compression at all. On the long-axis views, our model is ahead on every metric and its FID stays consistent at roughly $87$. Figs.~\ref{fig:sparsity_qualitative_3} and~\ref{fig:sparsity_qualitative_4} show the reconstructions of one subject.

% \begin{figure}[h]
% \centering
% \includegraphics[width=\linewidth]{figures/app_sparsity.pdf}
% \caption{Held-out reconstruction quality with every second, third and fourth
% SAX slice given (validation set); one model of ours for all slice counts,
% optimization-based baselines at convergence.}
% \label{fig:sparsity}
% \end{figure}

\begin{table}[h]
\centering
\caption{Every second, third and fourth SAX slice given:
withheld SAX slices and long-axis views. Best per block in bold, second best underlined.}
\label{tab:sparsity_full}
\resizebox{\linewidth}{!}{%
\begin{tabular}{llcccc@{\hskip 12pt}ccccccc}
\toprule
& & \multicolumn{4}{c}{Withheld SAX slices} & \multicolumn{7}{c}{Long-axis views} \\
\cmidrule(lr){3-6}\cmidrule(lr){7-13}
& & & & & & \multicolumn{4}{c}{PSNR $\uparrow$} & & & \\
\cmidrule(lr){7-10}
Given & Method & PSNR $\uparrow$ & SSIM $\uparrow$ & LPIPS $\downarrow$ & FID $\downarrow$ & 2ch & 3ch & 4ch & all & SSIM $\uparrow$ & LPIPS $\downarrow$ & FID $\downarrow$ \\
\midrule
every 2nd & Linear interpolation & 16.94 & 0.522 & \underline{0.143} & \underline{40.4} & -- & -- & -- & -- & -- & -- & -- \\
          & SIREN & 17.14 & 0.466 & 0.206 & 102.3 & 16.18 & 16.16 & 16.18 & 16.10 & 0.682 & 0.216 & 201.6 \\
          & Gaussian fitting & 15.53 & 0.510 & 0.184 & 92.4 & 14.99 & 15.29 & 15.13 & 15.08 & 0.681 & 0.217 & 119.0 \\
          & Meta-learned init. & 17.53 & 0.501 & 0.171 & 93.5 & 16.31 & 16.38 & 16.37 & 16.27 & 0.696 & 0.192 & 179.9 \\
          & Cohort-wide decoders & 17.07 & 0.492 & 0.247 & 104.1 & 16.31 & 16.16 & 16.42 & 16.22 & 0.683 & 0.274 & 162.0 \\
          & DMCVR & 17.46 & 0.547 & 0.198 & 78.1 & 16.25 & 16.39 & 16.08 & 16.15 & 0.718 & 0.204 & 183.4 \\
          & CaLID & \underline{20.17} & \underline{0.730} & \textbf{0.101} & \textbf{36.2} & \underline{16.82} & \underline{17.07} & \underline{16.65} & \underline{16.74} & \underline{0.754} & \underline{0.178} & \underline{112.0} \\
          & \textbf{Ours} & \textbf{21.50} & \textbf{0.736} & 0.154 & 68.6 & \textbf{17.16} & \textbf{17.67} & \textbf{17.07} & \textbf{17.18} & \textbf{0.763} & \textbf{0.171} & \textbf{87.0} \\
\midrule
every 3rd & Linear interpolation & 15.46 & 0.446 & \underline{0.157} & \textbf{30.3} & -- & -- & -- & -- & -- & -- & -- \\
          & SIREN & 15.44 & 0.388 & 0.229 & 104.0 & 15.20 & 14.98 & 15.49 & 15.15 & 0.639 & 0.243 & 176.1 \\
          & Gaussian fitting & 13.92 & 0.417 & 0.217 & 100.5 & 13.90 & 13.94 & 14.29 & 13.98 & 0.637 & 0.251 & 158.0 \\
          & Meta-learned init. & 15.98 & 0.429 & 0.185 & 90.5 & 15.50 & 15.43 & 15.80 & 15.51 & 0.658 & \underline{0.213} & 161.9 \\
          & Cohort-wide decoders & 15.52 & 0.421 & 0.263 & 103.0 & 15.44 & 15.05 & 15.68 & 15.32 & 0.634 & 0.311 & 209.7 \\
          & DMCVR & 16.12 & 0.494 & 0.210 & 69.8 & 15.31 & 15.43 & 15.42 & 15.31 & 0.687 & 0.235 & 206.1 \\
          & CaLID & \underline{18.06} & \underline{0.646} & \textbf{0.139} & \underline{41.5} & \underline{16.16} & \underline{16.31} & \underline{16.08} & \underline{16.09} & \underline{0.729} & 0.219 & \underline{131.8} \\
          & \textbf{Ours} & \textbf{20.45} & \textbf{0.704} & 0.168 & 68.6 & \textbf{17.02} & \textbf{17.40} & \textbf{16.99} & \textbf{17.02} & \textbf{0.756} & \textbf{0.180} & \textbf{86.5} \\
\midrule
every 4th & Linear interpolation & 14.55 & 0.398 & \underline{0.178} & \textbf{32.6} & -- & -- & -- & -- & -- & -- & -- \\
          & SIREN & 14.34 & 0.337 & 0.271 & 112.1 & 14.52 & 14.03 & 14.80 & 14.38 & 0.608 & 0.258 & 167.8 \\
          & Gaussian fitting & 13.02 & 0.373 & 0.241 & 103.8 & 13.32 & 13.14 & 13.65 & 13.29 & 0.614 & 0.265 & 176.3 \\
          & Meta-learned init. & 15.18 & 0.385 & 0.213 & 94.2 & 15.12 & 14.76 & 15.43 & 15.02 & 0.634 & \underline{0.219} & 156.5 \\
          & Cohort-wide decoders & 14.35 & 0.381 & 0.312 & 108.0 & 14.48 & 13.75 & 14.62 & 14.21 & 0.608 & 0.325 & 218.1 \\
          & DMCVR & 15.15 & 0.452 & 0.225 & 68.5 & 14.82 & 14.78 & 15.08 & 14.80 & 0.666 & 0.251 & 220.8 \\
          & CaLID & \underline{16.77} & \underline{0.583} & \textbf{0.157} & \underline{36.9} & \underline{15.74} & \underline{15.74} & \underline{15.80} & \underline{15.66} & \underline{0.706} & 0.245 & \underline{148.1} \\
          & \textbf{Ours} & \textbf{19.64} & \textbf{0.680} & 0.181 & 69.7 & \textbf{16.81} & \textbf{17.09} & \textbf{16.67} & \textbf{16.75} & \textbf{0.746} & \textbf{0.187} & \textbf{87.5} \\
\bottomrule
\end{tabular}}
\end{table}

\begin{figure}[h]
\centering
\includegraphics[width=\linewidth]{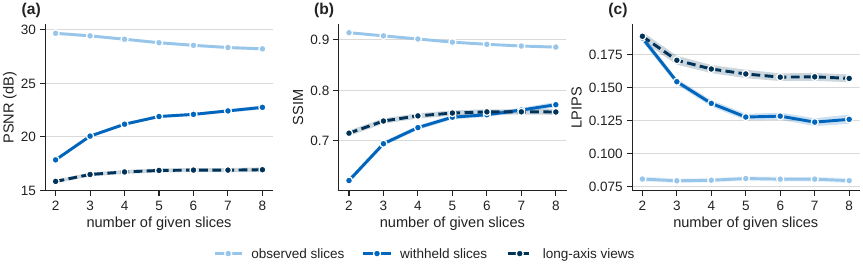}
%% [NOTATION] previous version (commented out):
% \caption{\todo{todo}Our model for $N=2$ to $8$ given slices spread evenly over the stack (test set; one sample, no guidance, no fitting), on the observed slices, the withheld slices and the long-axis views. Bands: $95\,\%$ confidence intervalse over subjects.}
%% [NOTATION] corrected version:
\caption{Reconstruction quality for $|\mathcal{A}|=2$ to $8$ available slices evenly spaced across the stack (test set, single sample, no guidance or fitting), evaluated on the observed slices, withheld slices, and long-axis views. Bands: 95\% confidence intervals over subjects.}
\label{fig:slices_sweep}
\end{figure}

Fig.~\ref{fig:slices_sweep} evaluates the effect of the number of input slices on reconstruction quality, using a single sample without semi-amortized fitting. Increasing the number of observed slices from $2$ to $8$ improves the held-out PSNR from $16.8$\,dB to $22.5$\,dB, while the LAX PSNR saturates at five slices. Conversely, the PSNR on the observed slices decreases from $27.3$\,dB to $25.7$\,dB. This trade-off can be attributed to the  fixed budget of $\Kanchor$ primitives: as more slices are provided, 
the same representational capacity must accommodate a larger set of observations. Overall, additional input slices improve reconstruction quality in unobserved regions at the expense of a modest reduction in fidelity to the observed slices.

\subsection{The Prior as an Initialization}
\label{app:prior_init}

\subsubsection{Semi-amortized Post-hoc Gaussian Fitting}
\label{app:posthoc}

\begin{figure}[h]
\centering
\includegraphics[width=\linewidth]{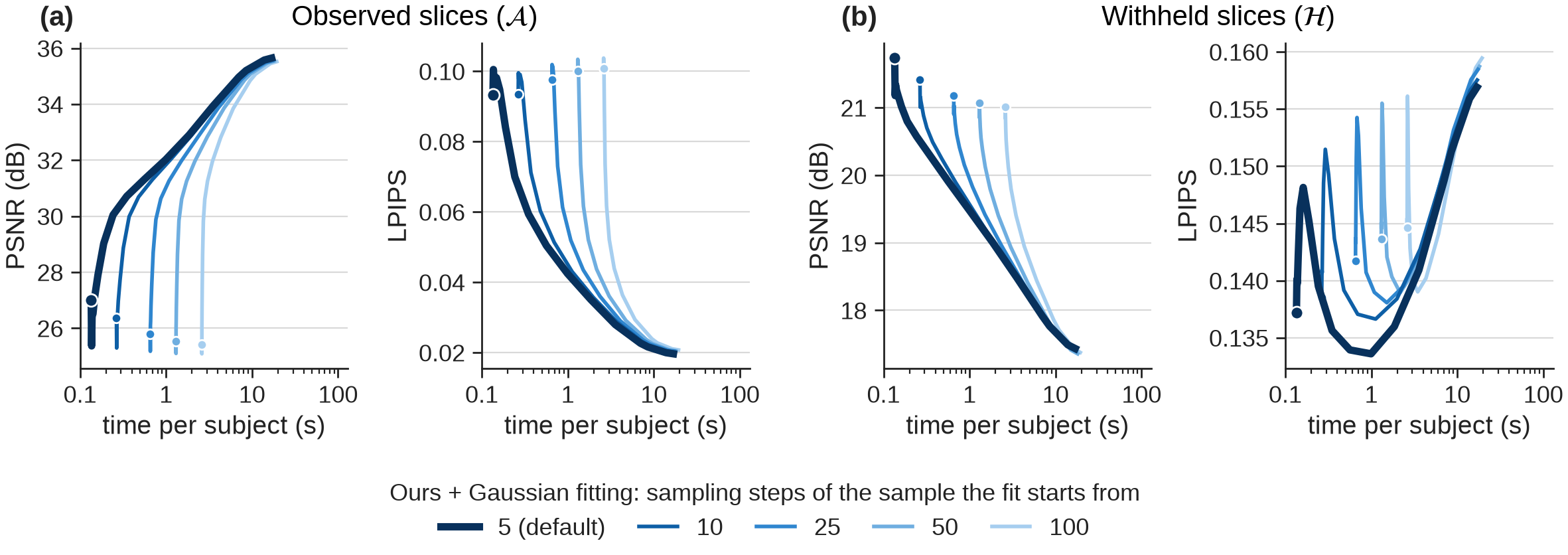}
\caption{Post-hoc Gaussian fitting versus per-subject runtime for $5$, $10$, $25$, $50$, and $100$ sampling steps. Dots denote initial samples.}
\label{fig:posthoc_steps}
\end{figure}

\begin{figure}[h]
\centering
\includegraphics[width=\linewidth]{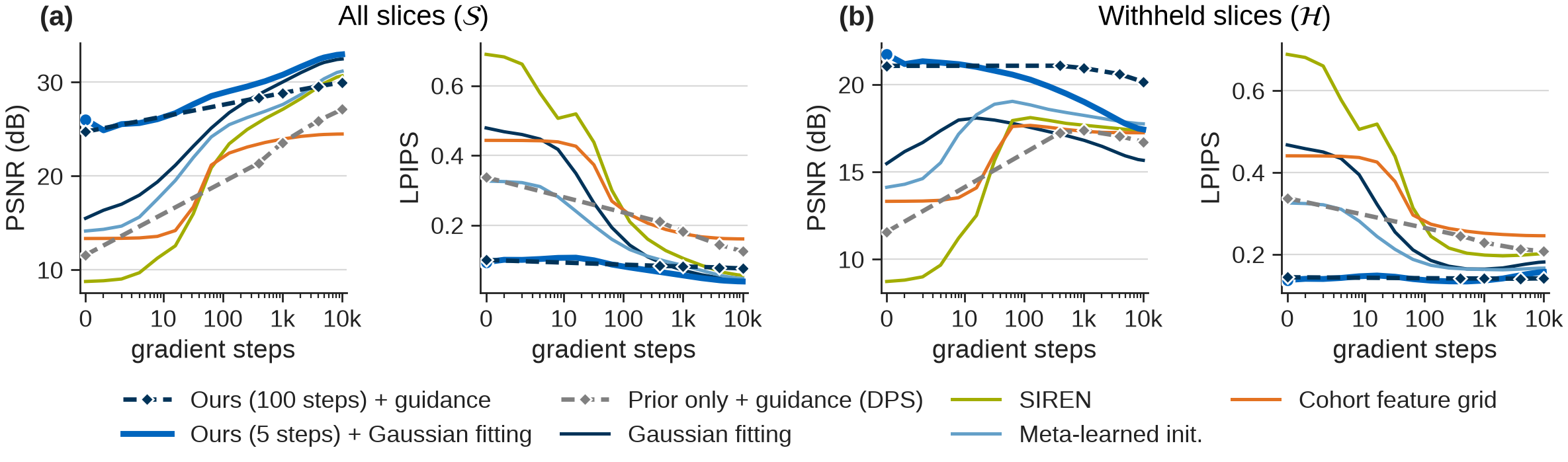}
\caption{Photometric guidance versus post-hoc fitting and optimization-based baselines. The dot denotes the five-step initialization for post-hoc fitting. Diamonds denote samples generated with 100 Euler steps and 0, 400, 1,000, 4,000, or 10,000 guidance updates.}
\label{fig:posthoc}
\end{figure}

Following semi-amortized inference~\cite{kim2018semi}, we initialize
per-subject Gaussian fitting with samples from the learned prior. Fig.~\ref{fig:posthoc_steps} shows that fitting improves observed-slice PSNR ($27.0$ to $35.7$\,dB for the 5-step sample) at the expense of withheld slices ($21.7$ to $17.4$\,dB) and long-axis views. Nevertheless, prior-based initialization retains a $1.8$\,dB advantage over image-based initialization on withheld slices after $10{,}000$ iterations (Fig.~\ref{fig:posthoc}).

The sampling budget has limited impact on subsequent fitting: initial differences of up to $1.6$\,dB decrease to within $0.2$\,dB across all metrics after approximately $100$ fitting iterations. At $3$\,s, the 5-step initialization achieves $33.6$\,dB on observed slices versus $31.1$\,dB for 100 steps. We therefore default to 5 sampling steps.

\subsubsection{Semi-amortized Guidance}
\label{app:guided}

The differentiable renderer $\mathcal{R}$ allows samples to be guided toward the observed slices during generation, in the spirit of diffusion posterior sampling~\cite{chung2023dps}. We compare the
predicted denoised endpoint $\hat{\mathbf{z}}_1$ with the observed slices using $\mathcal{L}_{\mathrm{rend}}^{\mathcal{A}}$, i.e., Eq.~\eqref{eq:render_loss} restricted to the voxels
$\mathcal{V}_{\mathcal{A}}$ of the available slices. Each guided Euler step is followed by $J$ gradient updates. With $\mathbf{v}_t = \mathbf{v}_\psi(\mathbf{z}_t,t,
\mathbf{c}_{\mathcal{A}})$, this gives
\begin{equation}
\begin{aligned}
    \mathbf{z} &\leftarrow \mathbf{z}_t + \Delta t\,\mathbf{v}_t, \\
    \mathbf{z} &\leftarrow \mathbf{z}
    - \lambda\,\nabla_{\mathbf{z}}\,
      \mathcal{L}_{\mathrm{rend}}^{\mathcal{A}}
      \big(\mathbf{z} + (1-t-\Delta t)\,\mathbf{v}_t\big)
    \quad (J\ \text{times}), \\
    \mathbf{z}_{t+\Delta t} &\leftarrow \mathbf{z},
\end{aligned}
    \label{eq:guidance}
\end{equation}
where $\mathbf{z}+(1-t-\Delta t)\mathbf{v}_t$ estimates the denoised endpoint at time $t+\Delta t$ with fixed velocity. The velocity remains fixed throughout each guided step, avoiding backpropagation through the transformer. Unlike post-hoc fitting (Appendix~\ref{app:posthoc}), guidance interleaves refinement with sampling, allowing the learned velocity field to regularize
the refined state.

We sample with $100$ Euler steps and guide the final $20$ ($t\geq0.8$) with step size $\lambda=2$ in standardized parameter space. We vary $J\in\{20,50,200,500\}$, yielding $400$ to $10{,}000$
gradient steps in total. With $400$ updates, observed-slice PSNR increases from $25.7$ to $29.4$\,dB without degrading withheld-slice PSNR ($21.1$\,dB). At $10{,}000$ updates, PSNR reaches
$31.1$, $20.2$, and $16.4$\,dB on observed slices, withheld slices, and long-axis views, respectively.

At matched observed-slice PSNR, guidance better preserves withheld-slice fidelity than post-hoc fitting ($0.9$ vs.\ $1.8$\,dB degradation), but incurs substantially higher runtime ($160$ vs.\ $0.6$\,s) and achieves lower peak observed-slice PSNR ($31.1$ vs.\ $35.7$\,dB) within the evaluated budgets.

%% ========================= Appendix: representation ===============
\subsection{Analysis of Learned Representations}
\label{app:representation}

We analyze the transformer features of our default model, conditioned on all SAX slices and evaluated on the target Gaussians at the sampling endpoint ($t=1$). Each Gaussian is assigned a tissue label (background, LV blood pool, LV myocardium, or RV blood pool) based on the segmentation at its center. Our analysis reveals that the learned generative prior implicitly encodes anatomical semantics and information relevant to clinical measurements. Although not explicitly trained for representation learning, the model offers a promising direction for extracting semantic cardiac information in a continuous, grid-independent domain.

\subsubsection{Spatial and Anatomical Attention}
\label{app:attention}

\begin{figure}[h]
\centering
\includegraphics[width=\linewidth]{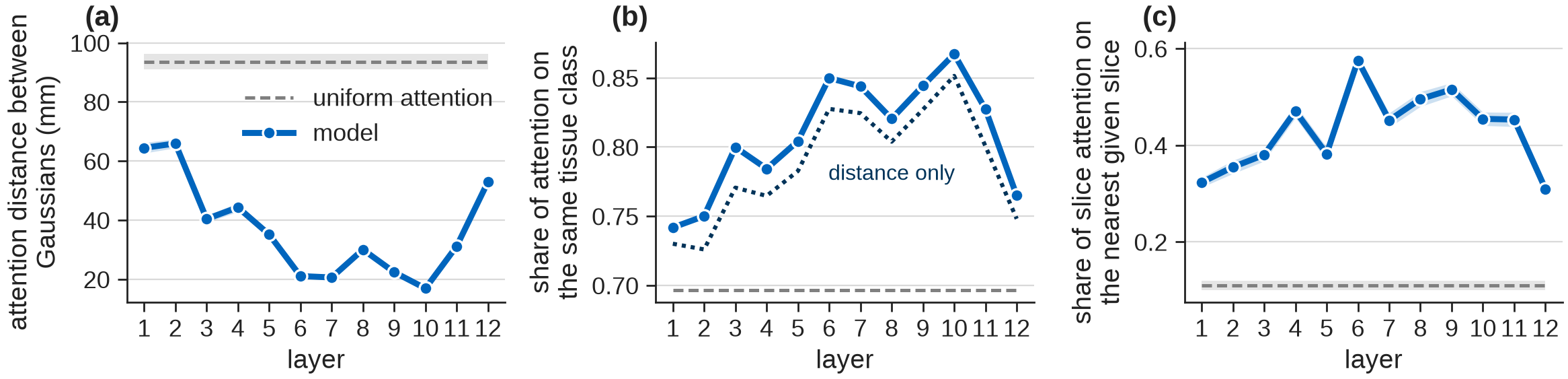}\\[4pt]
\includegraphics[width=\linewidth]{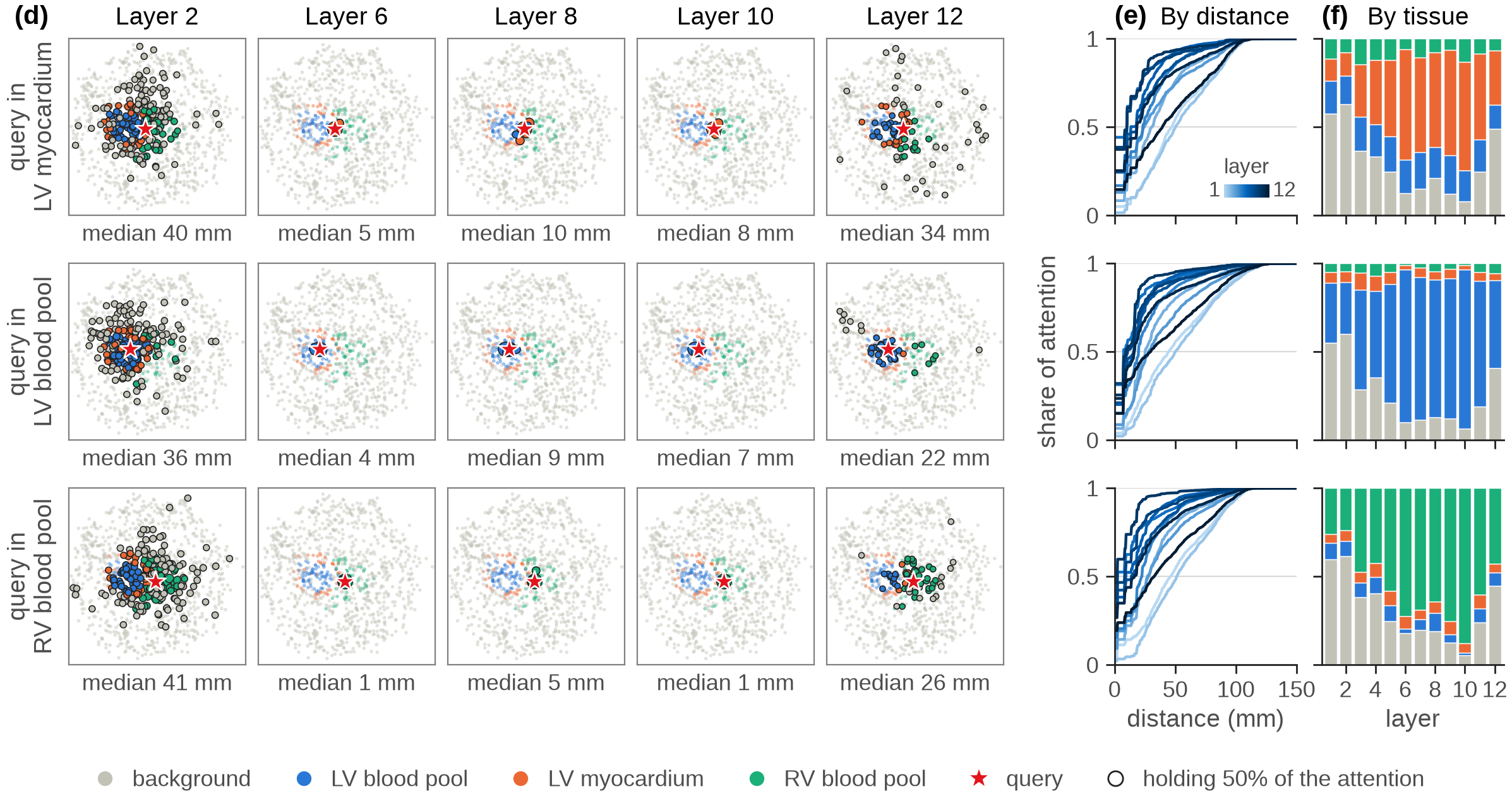}
\caption{Attention of the Gaussian tokens. Top, per layer, mean and standard deviation over $50$ validation subjects: (a) the mean distance of the attention between Gaussians, (b) its share on the same tissue class, (c) the share of the attention to slice tokens that goes to the nearest input slice; dashed: uniform attention. Bottom: for three query Gaussians of one subject (LV myocardium, LV blood pool, RV blood pool), the Gaussians that hold half of the attention in five layers.}
\label{fig:attention}
\end{figure}

Fig.~\ref{fig:attention} summarizes the attention of the Gaussian tokens. 
We query from within different cardiac regions (LV myocardium, LV and RV blood pool) and measure the attention to other Gaussians. Gaussians are then visualized depending on their attention weight (size) and tissue class (color).
Attention moves from global to local information with depth: the mean distance between a Gaussian and the Gaussians it attends to falls sharply in the first layers only to widen again in the last two layers (\ref{fig:attention}a). The widening comes with the Hungarian noise pairing. The same model trained with independent pairing, where the remaining correction of every Gaussian is its own, attends more locally in its last layers (Appendix~\ref{app:pairing}). Additionally, attention follows the anatomy as attention between Gaussians stays within the same tissue class (Appendix~\ref{fig:attention}b) largely as a consequence of the locality.

\subsubsection{Feature Analysis}
\begin{figure}[h]
\centering
\includegraphics[width=\linewidth]{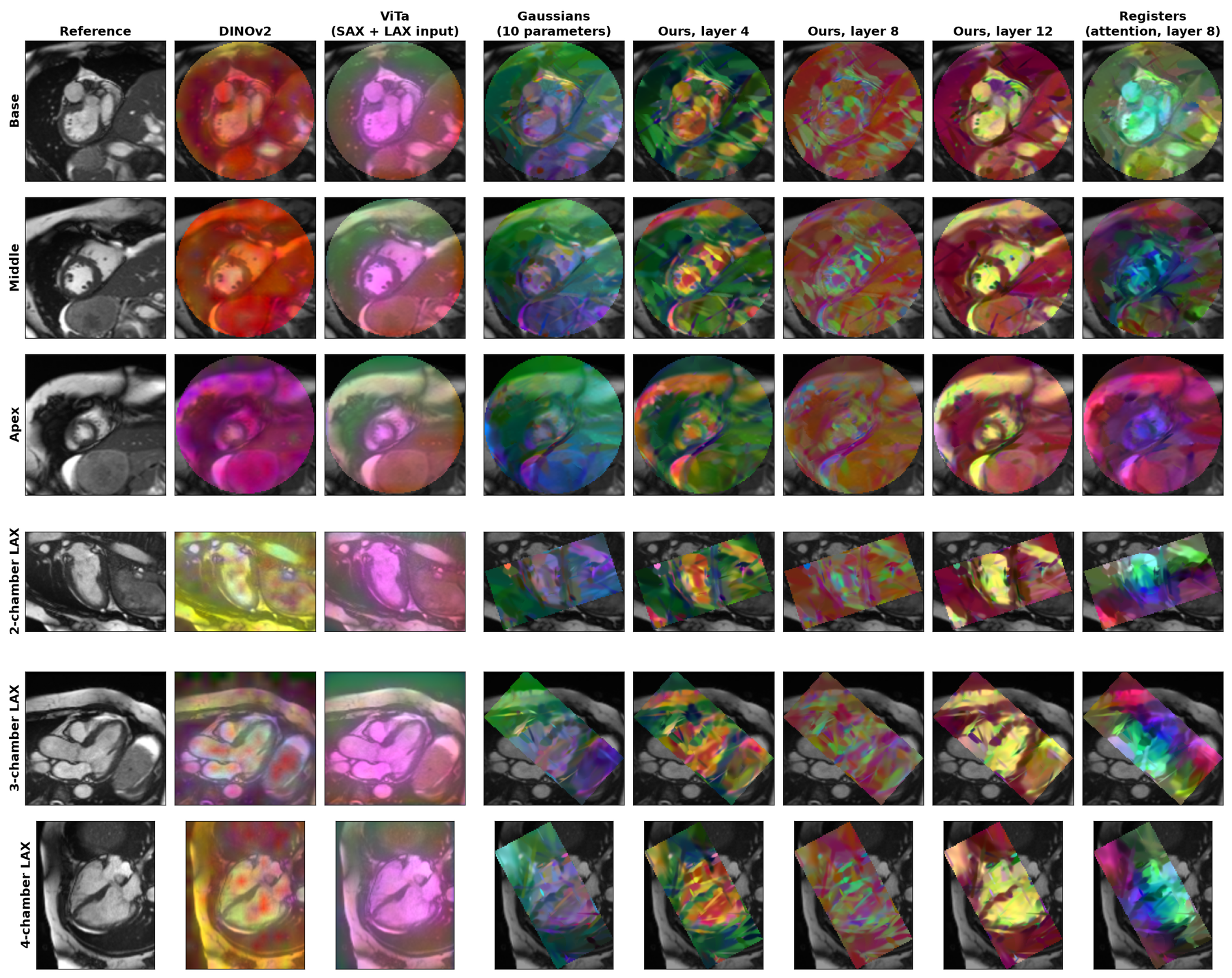}
\caption{PCA feature maps for three short-axis slices and three long-axis views of a validation subject. Our Gaussian features are rendered at layers 4, 8, and 12, including unseen long-axis planes. Brightness encodes acquired short-axis intensities or rendered long-axis intensities overlaid on the acquired images.}
\label{fig:pca_features}
\end{figure}

\paragraph{Feature maps across planes.}
Fig.~\ref{fig:pca_features} compares PCA feature maps of our denoiser, DINOv2~\cite{dinov2}, and ViTa~\cite{vita}. DINOv2 processes images independently, ViTa receives both short- and long-axis views, and our model is conditioned on short-axis slices only. We extract Gaussian tokens at layers 4, 8, and 12 ($t=1$) and render their first three principal components onto arbitrary planes.

DINOv2 features primarily distinguish slice positions and views, while ViTa features are largely homogeneous within the body.
Our features exhibit cross-plane anatomical consistency, progressing from coarse spatial organization to tissue boundaries with depth, consistent with the attention analysis (Appendix~\ref{app:attention}).
In the last layer, the features are mainly determined by intensity.
As a control, we render the first three principal components of each Gaussian's own ten parameters in the same way.
These vary smoothly with position and intensity and show none of the structure of the later layers.
We also visualize the register tokens, which we expected to hold more global information.
They detect the heart within SAX slices, but are not consistent across planes.

\begin{figure}[h]
\centering
\includegraphics[width=\linewidth]{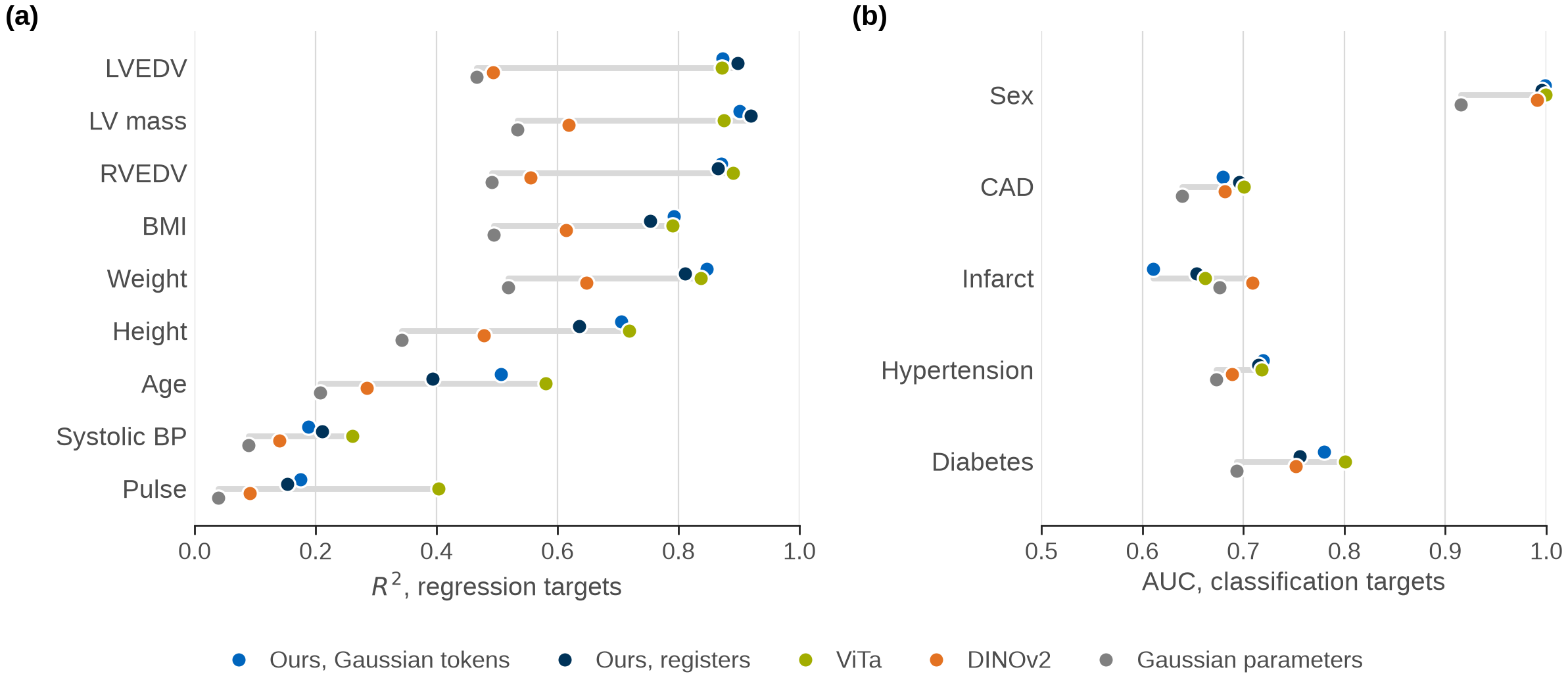}
\caption{Linear probes on frozen subject features: (a) regression $R^2$ and (b) classification AUC.
All methods use identical 5-fold splits of $3{,}182$ subjects, excluding missing labels and end-systolic targets.}
\label{fig:downstream}
\end{figure}

\paragraph{Subject-Level Downstream Probes.}
\label{app:probes}
Following ViTa~\cite{vita}, we evaluate frozen subject-level features using ridge and logistic regression with identical 5-fold cross-validation on $3{,}182$ UK Biobank subjects and within-fold regularization selection (Fig.~\ref{fig:downstream}). For our model, we mean-pool either the Gaussian
tokens or the register tokens after layer~8 ($t=1$); for the baselines, the ViTa encoder tokens or the DINOv2 short-axis patch tokens (PCA-reduced to 64 dimensions). As a control without learned features, we use the mean and
standard deviation of the 10 Gaussian parameters per subject. We restrict the
comparison to targets that do not require the end-systolic frame, which our model never receives, such as left ventricular end-diastolic volume (LVEDV), left ventricular mass (LV mass), and right ventricular end-diastolic volume (RVEDV).

Our Gaussian-token features closely match ViTa on end-diastolic cardiac measures and body size, and both clearly outperform DINOv2. The register tokens are the stronger descriptor of the heart, exceeding ViTa on LVEDV and LV mass, but are weaker than the
Gaussian tokens on body size and age. Gaussian parameter statistics alone
achieve only $0.47$--$0.53$ on cardiac measures, highlighting the contribution
of learned features. ViTa performs better on age, systolic blood pressure, and
pulse, potentially benefiting from temporal information. Disease classification differs by at most $0.09$ AUC across the learned features.

\subsection{Independent against Hungarian Noise Pairing}
\label{app:pairing}

\begin{figure}[h]
\centering
\includegraphics[width=\linewidth]{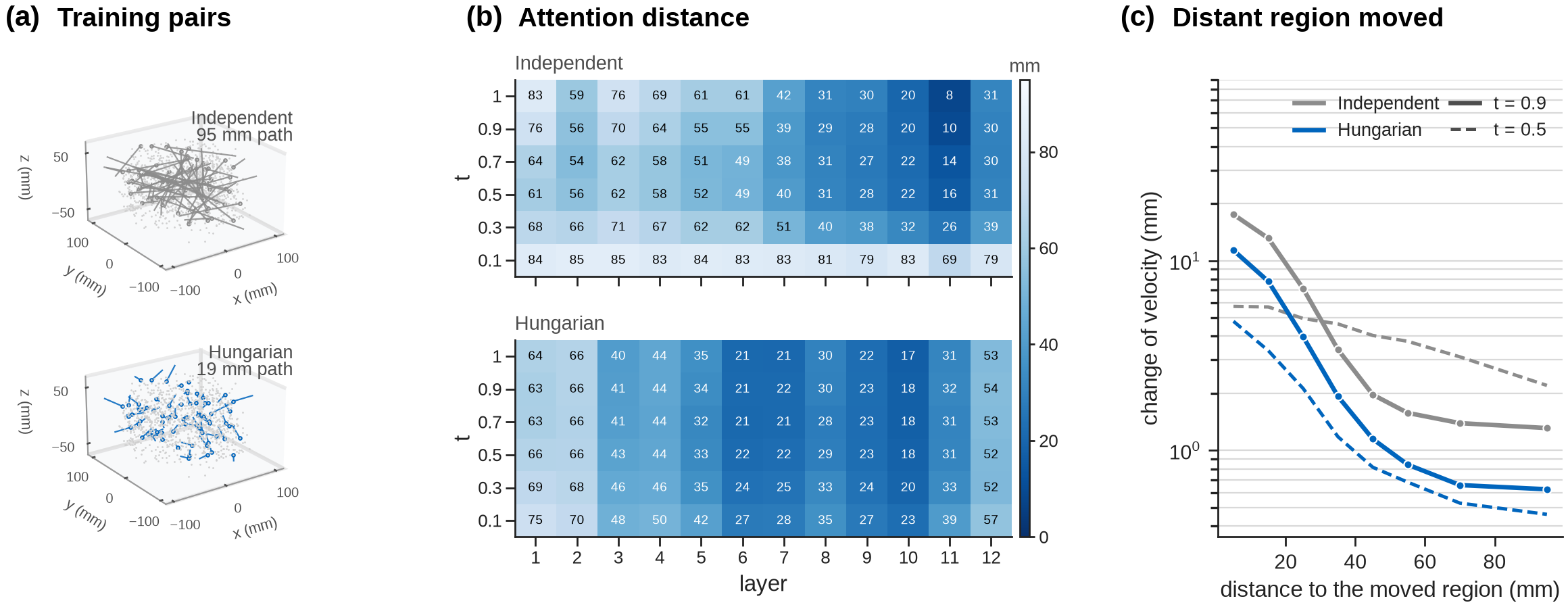}
\caption{Independent against Hungarian noise pairing. (a)~Training pairs of one test subject (world coordinates).
(b)~Mean attention distance per layer and $t$ (independent above, Hungarian below). (c)~Change of the predicted velocity
when a distant region is moved, against the distance to it ($t=0.9$ solid, $t=0.5$ dashed).}
\label{fig:pairing_app}
\end{figure}

We compare the final model with the same model trained with independent noise pairing (Table~\ref{tab:ablation}, rows (e) and (f)); the two differ only in the pairing, although they were trained for different numbers of steps. Hungarian pairing improves the perceptual quality of the withheld slices (lower LPIPS and FID) and the fit to the observed
slices, at a slightly lower PSNR on the withheld slices. Its samples vary more between draws while their bias is lower, in line with samples closer to the posterior.
The pairing changes what the denoiser has to learn. Under independent pairing, every Gaussian is paired with an unrelated noise point, so the training paths are long and cross each other (Fig.~\ref{fig:pairing_app}a). Hungarian pairing assigns each Gaussian a nearby noise point: the paths are short, and neighboring Gaussians start from neighboring noise and travel together. Late in sampling, the correction that is left is therefore small and shared by neighbors under Hungarian
pairing, whereas under independent pairing it is large and individual to every Gaussian.

This is reflected in the attention (Fig.~\ref{fig:pairing_app}b). The Hungarian model attends more locally in its middle layers but more widely in its last two layers, at every point of the sampling path, while the last layers of the independent model stay local. A deviation that the neighbors share cannot be detected by comparing a Gaussian with its immediate neighbors; the last layers of the Hungarian model therefore pool over a wider region. An individual deviation, in contrast, stands out against the neighbors, which is enough for the independent model.

% \subsection{Size of the Representation}
% \label{app:size}

% The gap to the optimization-based baselines is not a matter of capacity
% (Table~\ref{tab:baseline_size}): with a quarter or four times the parameters,
% none of them exceeds $17.9$\,dB. For our
% model, more primitives do not help either: the held-out PSNR decreases slightly
% from $K=1024$ to $4096$, although the target fits improve with $K$.

% \begin{table}[h]
% \centering
% \caption{Held-out PSNR against the size of the representation, given as the
% number $K$ of Gaussians with the same parameter count (validation set, every
% other slice withheld; baselines at convergence). Ours: one model per $K$, each
% with its own target fits; these models carry the semantic channels of
% Appendix~\ref{app:architecture}, without which the model with $K=1024$ reaches
% $21.19$\,dB. \TODO{$K=256$: run in progress.}}
% \label{tab:baseline_size}
% \begin{tabular}{lcccc}
% \toprule
% Method & $K=256$ & $1024$ & $2048$ & $4096$ \\
% \midrule
% SIREN & 17.05 & 17.14 & -- & 17.17 \\
% Gaussian fitting & 15.50 & 15.53 & -- & 15.54 \\
% Meta-learned init. & 17.88 & 17.53 & -- & 17.43 \\
% Cohort feature grid & 17.27 & 17.07 & -- & 17.30 \\
% \textbf{Ours} & \TODO{} & \textbf{20.77} & \textbf{20.59} & \textbf{20.07} \\
% \bottomrule
% \end{tabular}
% \end{table}

\subsection{Additional Discussions}
\label{app:adddiscussion}

\subsubsection{Why training on Gaussian representations needs a Photometric Loss}
\label{app:photometric_need}

Flow matching alone yields only an approximate posterior. In the weight sweep of section~\ref{sec:uncertainty}, the model trained without the rendering loss ($\alpha=0$) does not reach the best perception. This limitation extends beyond unobserved anatomy: without photometric supervision, the model poorly reproduces even the conditioning slices. A true posterior sample would agree with the observed slices up to the measurement noise. We argue that the rendering loss therefore has two roles: 
1) \textit{The targets are not unique:} our noise pairing (Appendix~\ref{app:hungarian}) resolves the ordering ambiguity through Hungarian
matching, respecting the permutation symmetry of Gaussian sets~\cite{klein2023equivariant}. However, independently fitted sets can represent the same anatomy with different primitives (e.g., one large
Gaussian or two small ones). The flow-matching loss thus regresses parameters that are less constrained by the conditioning slices than the rendered images, whereas the rendering loss is invariant to equivalent decompositions.
2) \textit{An error in parameter space is not an error in image space:} the flow-matching loss weights all standardized parameters equally, whereas the renderer is nonlinear and most sensitive to a few of them. Free-Range Gaussians reports the same dependence for 3D objects, where removing the rendering loss costs $1.8$\,dB~\cite{shabanov2026freerange}.

Our experiments support but do not isolate these hypotheses. Whether consistent fits across subjects, e.g., via shared-template initialization, enable flow matching alone to learn the conditioning remains an open question.

\section{Further Visualizations}
\label{app:more_examples}

\begin{figure}[h]
\centering
\includegraphics[width=\linewidth]{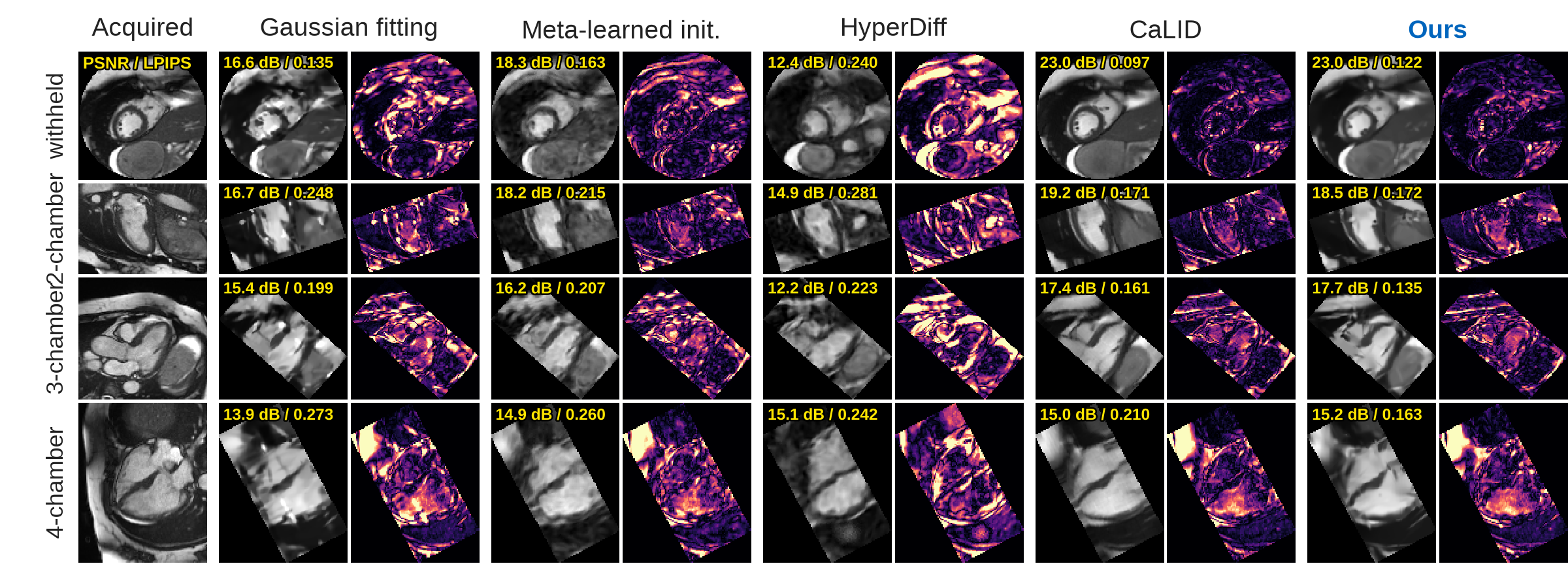}
\caption{Reconstruction of withheld SAX and 2-, 3- and 4-chamber LAX views. 
Methods only see every second SAX slice in the stack. For each method, rendered reconstructions and error maps are shown.}
\label{fig:more_examples_A}
\end{figure}

\begin{figure}[h]
\centering
\includegraphics[width=\linewidth]{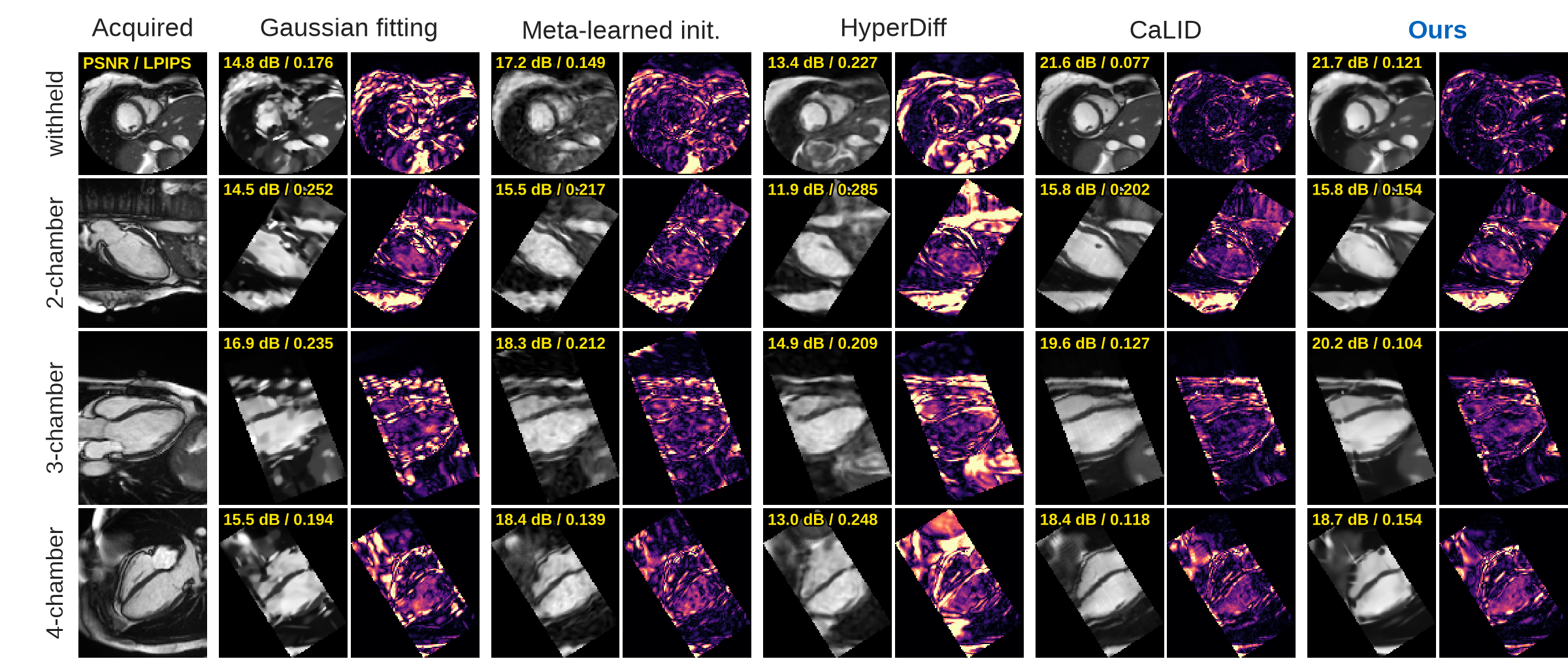}
\caption{Reconstruction of withheld SAX and 2-, 3- and 4-chamber LAX views. 
Methods only see every second SAX slice in the stack. For each method, rendered reconstructions and error maps are shown.}
\label{fig:more_examples_F}
\end{figure}

\clearpage

%% ========================= Appendix: evaluation ===============
\section{Evaluation Details}
\label{app:evaluation}

\paragraph{Hold-out protocols.}
In the protocol \emph{every $r$-th slice}, one slice in every $r$ consecutive slices of a stack is given and the other $r-1$ are withheld; $r=2$ is the default. For the input-slice sweep (Fig.~\ref{fig:slices_sweep}), $|\mathcal{A}|$ slices are selected evenly across the stack. Stacks with fewer slices than a protocol requires are left out of it.

\paragraph{Metrics.}
PSNR is computed over the pixels of the sampling region, pooled over the slices of a subject. 
SSIM and LPIPS are computed on whole images that are set to zero outside the region. All three are averaged over subjects. 
FID uses Inception features of the same images and is pooled over the cohort, against the acquired images at the same locations. 
The spread between samples is the standard deviation over samples of the rendered intensity, averaged over the region.

\section{Baselines}
\label{app:baselines}

\subsection{Baseline overview}
To isolate the effect of a prior, we evaluate two subject-specific baselines. 
As an implicit baseline we use SIREN coordinate networks~\cite{sitzmann2020siren}, and for explicit counterparts we use PoU-weighted Gaussian representations~\cite{dannecker2026svr}.
For our main experiments, our Gaussian representations utilize the image-based initialization of~\cite{zhang2025imageGS}. This initialization is relatively cheap and obtains better performance than randomly initialized Gaussians (see Appendix~\ref{app:weighting_ablation})

We compare against three implicit population priors. 
First, a meta-learned initialization of a SIREN network, where a set of starting weights are optimized cohort-wide via short subject-specific fittings~\cite{tancik2021learned}. 
Second, conditioned decoders, whereby a decoder is shared across a population, with latent vectors used to condition the decoder to model subject-specific features~\cite{park2019deepsdf}. 
Since under the compression setup a single-vector would be extremely large to be used as input, we model a subject representation as a coarse feature grid~\cite{lombardi2019neural}. 
At test time, the shared decoder is frozen.
A randomly initialized feature grid is then optimized through the frozen decoder in an auto-decoding fashion.
Third, weight-space diffusion, where a generative process learns to generate the weights of a trained SIREN~\cite{erkocc2023hyperdiffusion}. 
We supervise this method using the trained single-subject SIRENs.

All implicit baselines model the PSF using $Q=16$ Monte-Carlo samples during training and $Q=128$ during evaluation.
The smaller $Q=16$, providing noisier yet unbiased gradients, allowing us to maintain negligible fitting slow-downs.
We find that during inference, a high number of samples $Q=128$ is required in order to prevent significant drops in PSNR scores. 

For reference, we also compare against grid-based slice-densification baselines: DMCVR~\cite{dmcvr}, and CaLID~\cite{calid}.
These two are diffusion models that generate in-between SAX slices by interpolating latent representations produced by encoding slices using a variational auto-encoder. 
These methods are not compatible with the compression factors we impose on explicit/implicit representations, and as such posses an unfair advantage.
They are also unable to render slices based on slice acquisition geometry as the rest of the baselines do, and are fixed to their training resolution.
They should only be viewed as reference and not as actual competing methods.
Lastly, we also include a trilinear interpolation baseline.

\subsection{Single-subject SIREN}
\label{app:siren}

We set SIRENs as the implicit counterpart of per-subject Gaussian fitting.
This was implemented as one sinusoidal representation network (SIREN)~\cite{sitzmann2020siren} per subject from a random initialization, without any prior from other subjects.
The network was a coordinate MLP with five hidden layers of sine activations with frequency factor $\omega_0=30$, a linear output layer, and no input encoding.
We found frequency factor $\omega_0=30$ to perform best across a grid-search of various values.
We also considered Fourier-Feature networks~\cite{tancik2020fourier}, but settled for SIREN due to its increased metrics.
Its width was set by the parameter budget, which at $12\,\%$ compression, a width of $49$ gives $10{,}144$ parameters, matching the $10{,}240$ parameters of $N=1{,}024$ Gaussian primitives.

The inputs were the world coordinates of a query point, normalized by fixed scales shared by all subjects (the in-plane coordinates by the radius of the sampling region, the through-plane coordinate by $100$\,mm).
Weight initialization followed those described in \cite{sitzmann2020siren}.
We used the same initialization to fit all subjects.

\paragraph{Fitting.}
Each network was fitted to closely resemble the fitting process of the explicit counterparts.
SIREN fitting followed Eq.~\eqref{eq:fitting} for $T=10{,}000$ steps utilizing Adam, using a linear warm-up over the first $0.5\,\%$ of the steps followed by an exponential decay of the learning rate from $10^{-3}$ to $10^{-5}$.
Every step draws $8{,}192$ random voxels from the subject's sampling region.
Since the PSF convolution of an implicit representation has no closed form, each voxel intensity is predicted as the average of the network over $Q=16$ positions sampled from the Gaussian PSF of its slice (Appendix~\ref{app:PSF})~\cite{xu2023nesvor}.
For evaluation, renders use $Q=128$ samples per voxel.

\subsection{Flow Matching over Implicit Representations}
\label{app:inr_flow}

To isolate the role of the representation, we trained the same conditional flow-matching model over the weights of per-subject SIRENs~\cite{sitzmann2020siren} instead of over Gaussian primitives, following HyperDiffusion~\cite{erkocc2023hyperdiffusion}.
The source distribution is the random initialization of the SIREN, with every weight standardized by the standard deviation of its initialization, so that the flow transports a freshly initialized network to a fitted one, mirroring Eq.~\eqref{eq:fitting}.
The transformer blocks, slice conditioning, optimizer and evaluation are shared with our model (Appendix~\ref{app:architecture}), so that the two priors differed only in the generated representation.
Each neuron forms one token, holding its incoming weights and bias. 
The only differences in the architecture concerns token ordering.
Since neurons of different layers have different numbers of incoming weights, each layer has its own linear input and output projection, and a learned positional embedding is added to every token.
This is unlike Gaussian tokens which need no such embedding, as they form an unordered set.
In our experience, flow matching over network weights was considerably less stable than over Gaussian primitives.
We describe our attempts to stabilize it and discuss the likely causes.

\paragraph{Canonical alignment of SIRENs.}
To account for permutation invariance, we aligned the order of neurons at each layer using a canonical alignment.
A SIREN represents the same function under two weight-space symmetries: the hidden neurons of a layer can be reordered, and, since the sine is odd, the incoming weights, bias, and outgoing weights of a neuron can be jointly negated.
We tried to remove these symmetries by bringing all networks into one canonical ordering through weight matching~\cite{ainsworth2022git}, further extended to sign flips.
For each hidden layer, the similarity between a neuron of a reference network and a neuron of the network to align, is the inner product of their incoming weights and biases plus that of their outgoing weights.
A Hungarian assignment~\cite{kuhn1955hungarian} then maximizes the total absolute similarity, with the sign of each matched similarity determining whether the neuron is flipped.
As the assignment of one layer changes the similarities of its neighbors, we initialize with a forward pass on the incoming weights alone and then sweep over all layers until no assignment changes.
We obtained the reference network by alternating between aligning all fits to the reference and averaging them, starting from their plain average.

We applied this matching in two places.
First, matching was applied to the targets, so that all fits share one neuron ordering.
As all SIRENs were fitted from the same initial network, they turned out to already be in a common ordering.
We found that fewer than $1\,\%$ of the hidden neurons moved, and the spread of the fits around their mean was unchanged.
Second, matching was applied to the noise samples.
Aligning each noise sample to its target is the counterpart of the Hungarian pairing on Gaussian described in Appendix~\ref{app:hungarian}.
Since the source distribution is invariant to both symmetries, sampling is unaffected.
We found this shortened the transport paths by only $13$--$20\,\%$, far less than the pairing of Gaussian centers in the explicit counterpart.

\begin{figure}[h]
  \centering
  \includegraphics[width=\textwidth]{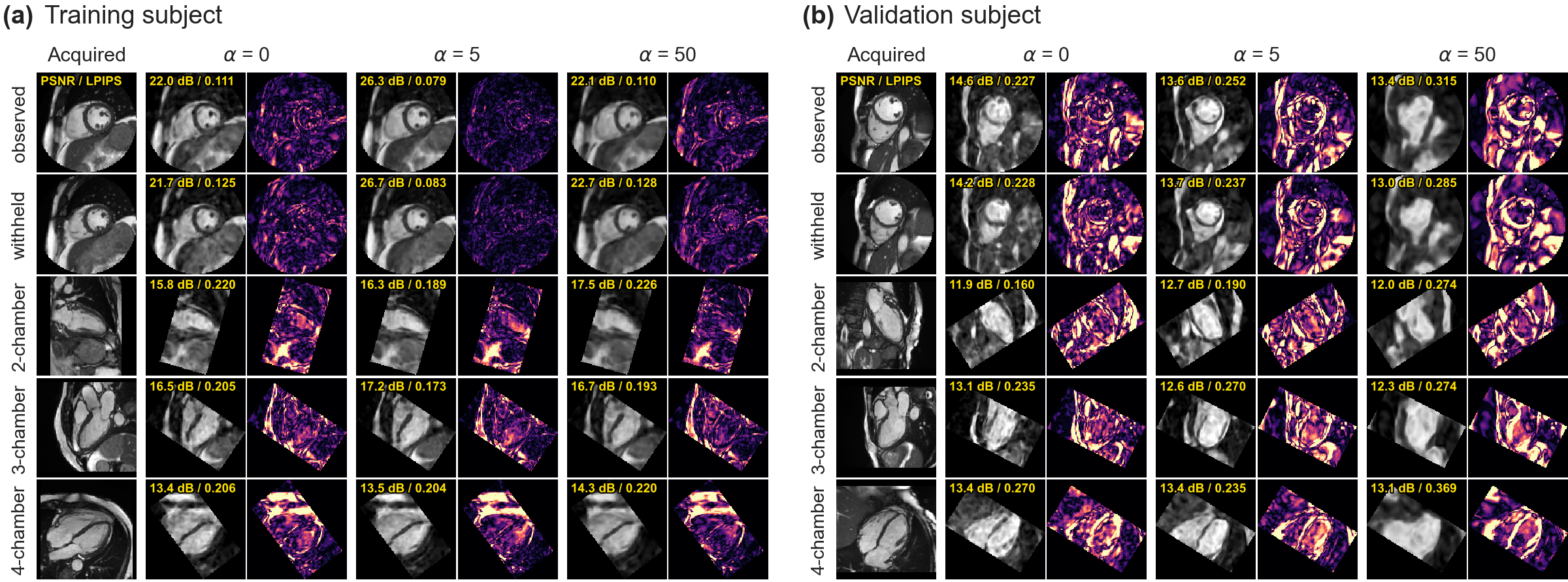}
  \caption{Samples of the weight-space flow prior trained across various rendering loss weights $\alpha$. Reconstructions and error maps in (a) show inference on a training subject and (b) a validation subject. The prior is conditioned on every other short-axis slice. The prior reproduces training subjects with very high fidelity, but does not generalize to the validation subject at any $\alpha$ weight.}
  \label{fig:inr_weight_train_val}
\end{figure}

\paragraph{Effect of rendering weight.}
Figure~\ref{fig:inr_weight_train_val} shows generated samples for a training and a validation subject.
At every rendering weight $\alpha$, the model reconstructs training subjects with high fidelity but fails to generalize to validation subjects, and the gap widens as $\alpha$ increases.
We attribute this to the sensitivity of the rendered image to the weights.
For Gaussian primitives, an approximately correct endpoint $\hat{\mathbf{z}}_1$ still renders a blurred yet plausible image, so the rendering loss decreases smoothly as the endpoint improves.
For a SIREN, every weight has global support, and an approximately correct endpoint renders a disorganized, noisy volume.
The rendering loss is therefore only small once the endpoint is nearly exact, which the model can achieve on training subjects by memorizing their fits, but not on unseen subjects.
We suspect that a larger $\alpha$ thereby favors memorization instead of learning a well-behaved flow-matching transport.
We also observe that flow on implicit weights is very sensitive to the number of Euler steps taken to infer $\hat{\mathbf{z}}$. 
Any step numbers above or below the ones used during training added substantially increased noise to generated samples.
After a short hyper-parameter search, we settled on $\alpha=5$, which gave the best PSNR on validation subjects.

\begin{figure}[h]
  \centering
  \includegraphics[width=\textwidth]{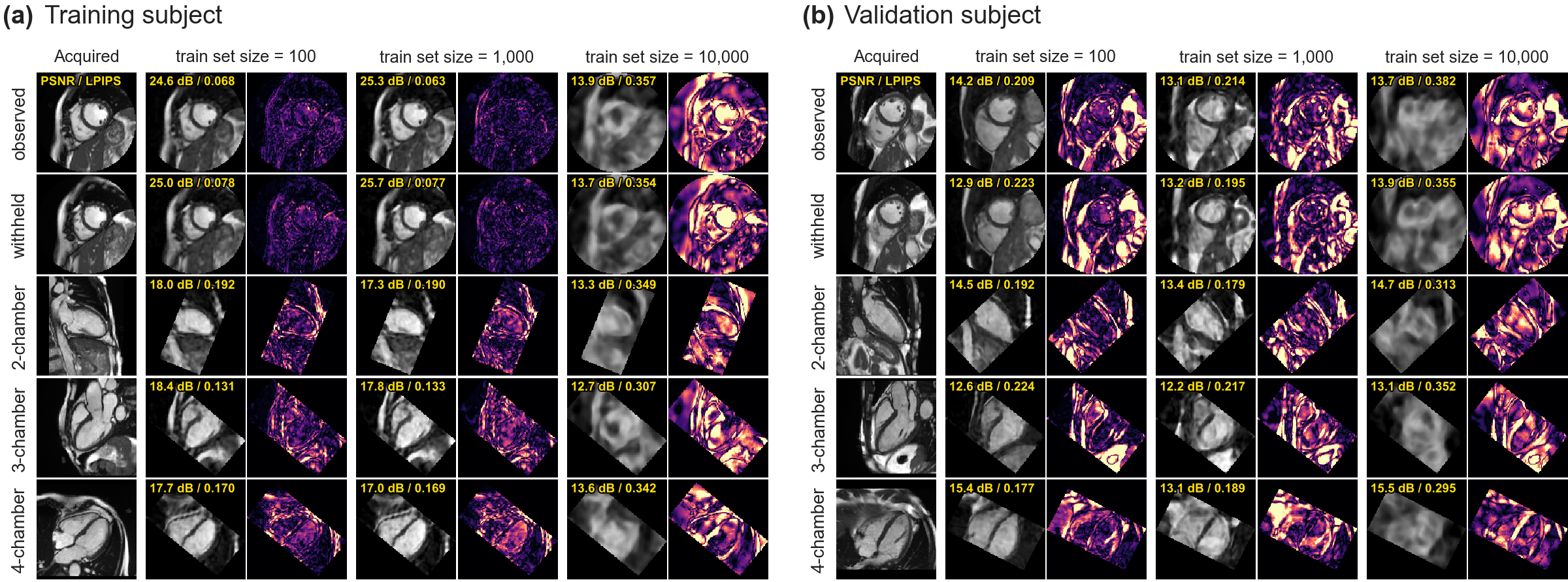}
  \caption{Samples of the weight-space flow prior trained on varying training set sizes. Reconstructions and error maps in (a) show inference on a training subject and (b) a validation subject. The prior is conditioned on every other short-axis slice. The prior reproduces training subjects with very high fidelity. Models trained on low population sizes generate realistic images, but with incorrect anatomical features. Models trained on higher population sizes do not seem to learn to produce visually clear images, producing extremely noisy samples.}
  \label{fig:inr_cohort_train_val}
\end{figure}

\paragraph{Dataset size.}
When first attempting to train on $10{,}000$ subjects, initial results hardly generated anything beyond noise.
As such, we trained on cohorts of $100$, $1{,}000$ and $10{,}000$ subjects.
Figure~\ref{fig:inr_cohort_train_val} shows generated samples for a training and a validation subject.
We observed that with $10{,}000$ subjects, the samples never rendered beyond noise.
Using $1{,}000$ subjects produced still noisy, yet recognizable structures.
On $100$ subjects, the model generated clear images that were, however, not anatomically faithful to the conditioning slices, which we attribute to memorization of individual weight vectors.
As such, we had to resort to using the $1{,}000$-subject model.

We hypothesize that failure follows from the structure of the target distribution.
Since similar anatomies are mapped to distant, nearly unrelated weight vectors, the model cannot infer the weights of an unseen subject from those of similar training subjects, and can only fit the distribution by memorizing its samples.
A small cohort can be memorized, without learning the conditioning.
A large cohort cannot, and the velocity field then regresses towards an average over many incompatible targets, which in weight space does not correspond to a meaningful function.

\paragraph{Why explicit representations are better behaved.}
We believe the difference lies in locality.
Every parameter of a Gaussian primitive has limited local support, as well as a spatial meaning to their position, extent, and an intensity in a world frame shared by all subjects.
Similar anatomies therefore yield similar parameter sets, an error in one primitive affects the field only in its neighborhood, and intermediate states of the flow remain valid representations that render meaningful images.
In an implicit representation, every weight influences the field everywhere, the mapping from anatomy to weights is neither smooth nor shared across subjects.
Averages or interpolations of weights do not correspond to averages or interpolations of the represented fields.

\newpage
\section{Summary of Notation}
\label{app:notation}

{\small
\begin{longtable}{@{}p{0.34\linewidth}p{0.62\linewidth}@{}}
\caption{Summary of notation.}\label{tab:notation}\\
\toprule
Symbol & Meaning \\
\midrule
\endfirsthead
\multicolumn{2}{@{}l}{\textit{Table~\thetable\ (continued)}}\\
\toprule
Symbol & Meaning \\
\midrule
\endhead
\midrule
\multicolumn{2}{r@{}}{\textit{continued on next page}}\\
\endfoot
\bottomrule
\endlastfoot

\multicolumn{2}{@{}l}{\textit{Images and slices}} \\*
$\Omega \subset \mathbb{R}^3$
& world coordinate system \\
$\mathbf{x}$, $\mathbf{x}_v$
& world coordinate; center of voxel $v$ \\
$\mathcal{I}$
& underlying anatomical intensity field \\
$I$, $I_s$
& acquired image, $I=\{(\mathbf{x}_v,i_v)\}_{v\in\mathcal{V}}$; image of slice $s$ \\
$v$, $i_v$, $\hat{i}_v$
& voxel index; measured and rendered voxel intensity \\
$s$, $g_s$
& slice index; acquisition geometry (pose, pixel size, slice thickness) \\
$\mathcal{S}$, $\mathcal{A}$, $\mathcal{H}$
& index sets of all acquired slices, available slices $\mathcal{A}\subseteq\mathcal{S}$, and withheld slices $\mathcal{H}=\mathcal{S}\setminus\mathcal{A}$ \\
$|\mathcal{A}|$
& number of available slices \\
$\mathbf{y}$
& acquired slices, $\mathbf{y}=\{(I_s,g_s)\}_{s\in\mathcal{S}}$ \\
$\mathcal{V}$, $\mathcal{V}_{\mathcal{S}}$, $\mathcal{V}_{\mathcal{A}}$, $\mathcal{V}_{\mathcal{H}}$
& voxel set; voxels of all ($\mathcal{V}_{\mathcal{S}}=\mathcal{V}$), available, and withheld slices \\
$r$
& hold-out stride: one slice in every $r$ slices is available \\

\midrule
\multicolumn{2}{@{}l}{\textit{Representations}} \\*
$f_\theta$, $\theta$
& continuous representation $f_\theta:\Omega\rightarrow\mathbb{R}$; its parameters \\
$\theta^{(0)}$, $\theta^{(t)}$, $\theta^{(T)}$
& initial parameters; parameters after $t$ fitting steps; fitted parameters after $T$ steps \\
$t$, $T$
& fitting step index (in $\theta^{(t)}$ only); total number of fitting steps ($T=10{,}000$) \\
$p_{\mathrm{init}}$, $p_{\mathrm{fit}}$
& initialization distribution, $\theta^{(0)}\sim p_{\mathrm{init}}$; distribution of fitted parameters across subjects, $\theta^{(T)}\sim p_{\mathrm{fit}}$ \\
$\gamma$
& step size of the fit \\
$\mathcal{L}_{\mathrm{rec}}$, $\hat{i}_v(\theta)$
& reconstruction loss of a single-subject fit; intensity predicted for voxel $v$ under parameters $\theta$ \\
$\mathbf{W}_l$, $\mathbf{b}_l$, $l$, $L$
& weights and biases of layer $l$ of an implicit representation; layer index; total layers \\
$\omega_0$
& frequency factor of the sine activations of a SIREN ($\omega_0=30$) \\
$N$, $d$
& number of primitives; parameters per primitive ($d=10$) \\
$n$, $j$
& primitive index; summation index of the normalization \\
$\theta_n=(\boldsymbol{\mu}_n,\mathbf{\Sigma}_n,c_n)$
& parameters of primitive $n$: center, covariance and intensity \\
$\mathbf{L}_n$, $\mathbf{d}_n$, $\boldsymbol{\ell}_n$
& lower-triangular Cholesky factor of the precision, $\mathbf{\Sigma}_n^{-1}=\mathbf{L}_n\mathbf{L}_n^\top$; its raw diagonal and off-diagonal parameters \\
$G(\mathbf{x};\boldsymbol{\mu},\mathbf{\Sigma})$
& unnormalized Gaussian kernel \\
$w_n(\mathbf{x})$
& partition-of-unity weight of primitive $n$ \\
$\delta$
& small constant for numerical stability \\
$f^{\text{add}}_\theta$, $f^{\text{PoU}}_\theta$
& field with additive and with partition-of-unity weighting \\
$k$, $\mathcal{K}(\mathbf{x})$, $f^{(k)}_\theta$
& number of nearest primitives per query ($k=32$); the $k$ nearest primitives of $\mathbf{x}$; field restricted to them \\
$B$
& number of sampled pixels per optimization step \\

\midrule
\multicolumn{2}{@{}l}{\textit{Rendering and point-spread function}} \\*
$\mathcal{R}(\mathbf{x}_v; f_\theta, g_s)$
& rendered intensity $\hat{i}_v$ of voxel $v$ in slice $s$ \\
$\mathrm{PSF}_s$, $\phi_s$
& point-spread function of slice $s$; its Gaussian approximation $\mathcal{N}(\mathbf{0},\mathbf{\Sigma}^{\text{PSF}}_s)$ \\
$*$
& spatial convolution \\
$\mathbf{\Sigma}^{\text{PSF}}_s$, $\mathbf{D}_s$, $\mathbf{R}_s$
& PSF covariance in world coordinates; in the frame of slice $s$; rotation between the two frames \\
$\Delta_x$, $\Delta_y$, $\Delta_z$, $\kappa$
& in-plane pixel sizes and slice thickness; ratio of FWHM to standard deviation \\
$\eta_{n,s}$
& attenuation of primitive $n$ under the PSF of slice $s$ \\
$\hat{i}^{\text{add}}_v$, $\hat{i}^{\text{PoU}}_v$
& analytically rendered intensity of the additive and of the PoU field ($\hat{i}^{\text{PoU}}_v=\hat{i}_v$) \\
$\bar{i}^{\,\text{PoU}}_v$
& exact PSF-weighted average of the PoU field at voxel $v$ \\
$M(\mathbf{x})$
& local kernel mass, $M(\mathbf{x})=\sum_{j} G(\mathbf{x};\boldsymbol{\mu}_j,\mathbf{\Sigma}_j)$ \\
$\mathbb{E}_v$, $\mathrm{Cov}_v$
& expectation and covariance over positions $\mathbf{x}\sim\mathcal{N}(\mathbf{x}_v,\mathbf{\Sigma}^{\text{PSF}}_s)$ \\
$\sigma_{\min}$, $\sigma_{\text{PSF}}$, $\Delta$
& smallest extent of the local primitives and PSF standard deviation along a given direction; voxel spacing \\
$Q$, $\mathbf{x}^{(q)}$
& number of Monte-Carlo samples per voxel; $q$-th sampled position \\

\midrule
\multicolumn{2}{@{}l}{\textit{Flow matching and objective}} \\*
$t$, $\Delta t$
& flow time in $[0,1]$; Euler step size \\
$\mathbf{z}_0$, $\mathbf{z}_1$, $\mathbf{z}_t$
& noise sample; training target (standardized parameters of the Gaussian fit to $\mathcal{S}$); state at flow time $t$ \\
$p_0$, $p_1$, $\mathbf{I}$
& source distribution $\mathcal{N}(\mathbf{0},\mathbf{I})$; target distribution; identity matrix \\
$\tau$, $\mathbf{c}$, $\mathbf{c}_s$, $\mathbf{c}_{\mathcal{A}}$
& tokenizer; full conditioning tokens $\mathbf{c}=\tau(\mathbf{y})$; tokens of slice $s$; available tokens $\mathbf{c}_{\mathcal{A}}=\{\mathbf{c}_s\}_{s\in\mathcal{A}}$ \\
$p_{\mathrm{fit}}(\mathbf{z}_1\mid\mathbf{c}_{\mathcal{A}})$, $p_\psi(\mathbf{z}_1\mid\mathbf{c}_{\mathcal{A}})$
& conditional distribution of fitted representations; learned conditional distribution \\
$\mathbf{u}_t$, $\mathbf{v}_\psi$, $\psi$
& target velocity; learned velocity field; network parameters \\
$\mathcal{D}$, $f_{\mathbf{z}}$
& decoding of standardized parameters, $\theta=\mathcal{D}(\mathbf{z})$; decoded representation, $f_{\mathbf{z}}\equiv f_{\mathcal{D}(\mathbf{z})}$ \\
$\hat{\mathbf{z}}_1$
& predicted denoised endpoint, $\hat{\mathbf{z}}_1=\mathbf{z}_t+(1-t)\,\mathbf{v}_\psi(\mathbf{z}_t,t,\mathbf{c}_{\mathcal{A}})$ \\
$\mathcal{L}_{\mathrm{FM}}$, $\mathcal{L}_{\mathrm{rend}}$, $\mathcal{L}$
& flow-matching loss; rendering loss on $\mathcal{S}$; combined training objective \\
$\alpha$, $\alpha(t)$
& maximum and time-dependent rendering-loss weight \\

\midrule
\multicolumn{2}{@{}l}{\textit{Reconstruction ambiguity}} \\*
$p(\mathcal{I}\mid\mathbf{y}_{\mathcal{A}})$
& true anatomical posterior given the available slices (equivalently $p(\mathcal{I}\mid\mathbf{c}_{\mathcal{A}})$) \\
$q(f_{\mathbf{z}}\mid\mathbf{y}_{\mathcal{A}})$
& approximate posterior over representations given the available slices \\
$\mathbf{m}$, $\mathbf{C}$
& pointwise mean and covariance of the true posterior \\
$\hat{\mathbf{m}}$, $\hat{\mathbf{C}}$
& pointwise mean and covariance of the approximate posterior \\

\midrule
\multicolumn{2}{@{}l}{\textit{Architecture and noise pairing}} \\*
$\mathbf{c}_{s,p}$, $\Gamma(g_s)$
& token of patch $p$ of slice $s$; per-pixel encoding of the acquisition geometry $g_s$ \\
$P$, $p$, $\mathbf{W}$, $E_{\mathrm{pos}}$
& patch size; patch index; patch embedding; in-plane positional encoding \\
$\Vert$, $\mathrm{LN}$, $\mathrm{Proj}$
& channel concatenation; layer normalization; learned linear projection \\
$\pi$, $\pi^\star$, $\mathfrak{S}_N$
& permutation; optimal assignment; set of permutations of $N$ elements \\
$\boldsymbol{\mu}_{0,n}$, $\boldsymbol{\mu}_{1,n}$
& noise and target centers in millimeters \\
$b$
& maximum block size in hierarchical noise pairing \\

\midrule
\multicolumn{2}{@{}l}{\textit{Guidance}} \\*
$\mathcal{L}^{\mathcal{A}}_{\mathrm{rend}}$
& rendering loss restricted to the available slices $\mathcal{A}$ \\
$\lambda$, $J$, $\mathbf{v}_t$
& guidance step size; gradient updates per guided Euler step; fixed velocity of that step \\

\end{longtable}
}

\end{document}